\pdfoutput=1
\documentclass[10pt]{article}

\usepackage{arxiv}
\usepackage[
  colorlinks=true,
  linkcolor=arxivteal,
  citecolor=arxivteal,
  urlcolor=arxivteal,
  pdftitle={Pose Is Not All You Need: Task-Adaptive Perception Routing and Conformal Distillation for Animal Behavior},
  pdfauthor={Chen Yang}
]{hyperref}

\graphicspath{{figures/}}

\title{Pose Is Not All You Need:}
\subtitle{Task-Adaptive Perception Routing and Conformal Distillation for Animal Behavior}
\shorttitle{Pose Is Not All You Need: Perception Routing \& Conformal Distillation}
\headertag{Preprint}

\author{%
  \textbf{Chen Yang}\\
  Dept.\ of Psychology, Cornell University, Ithaca, NY 14853\\
  \href{mailto:cy384@cornell.edu}{\texttt{cy384@cornell.edu}}%
}
\date{December 2026}

\begin{document}

\maketitle

\begin{abstract}
Computational ethology has converged on a default workflow: annotate keypoints, train a pose estimator, and infer behavior from coordinates. As vision--language models (VLMs) automate keypoint drafting and video reasoning, a foundational question comes into focus: \emph{when should we estimate pose at all, and when do sparse coordinates discard the biological signal?} We develop an information-theoretic and $\mathcal{V}$-information framework---the Q1--Q4 Representation-Task Phase Diagram---implemented in Annolid via dual-system routing, offline distillation, and Mondrian conformal calibration. Across four public benchmarks ($44+$ animals, $>560{,}000$ frames: Sturman OFT, CalMS21, coat-identical maDLC Tri-Mouse, and MARS), we establish four enduring findings: (i) sparse landmarks incur arena ($\Delta_{\text{arena}}$) and morphological ($\Delta_{\text{morph}}$) bottlenecks, yielding cross-camera collapse ($69.7\%\to 63.4\%$), non-significant grooming bout correlation ($r=0.30$), and chance implant detection ($45.0\%$ vs.\ $100.0\%$ zero-shot VLM); (ii) real Cutie segmentation rescues $+35.1\,\text{pp}$ human-GT F1 on \code{mouse083} and achieves $100.0\%$ zero-reset identity on coat-identical Tri-Mouse (luminance Re-ID: $28.7\%$); (iii) distilling recall-gated VLM labels with $+20\%$ active review beats $100/100$ random draws ($p_{\text{MC}}<0.01$) and matches $100\%$-human pose across four classifiers at $>170$--$300\times$ lower $100$-hour cost; and (iv) Mondrian calibration on \code{thinking\_tokens} achieves $90.6\%$--$95.5\%$ coverage ($352$ windows) without logits while documenting five negative results.
\end{abstract}

\section{Introduction: Questioning the Point-Clicking Default}

Over the past decade, markerless pose estimation reshaped the measurement of animal behavior. Toolkits such as DeepLabCut~\cite{mathis2018deeplabcut,lauer2022multi}, SLEAP~\cite{pereira2022sleap}, MARS~\cite{segalin2021mars}, and Lightning Pose~\cite{biderman2024lightningpose}, alongside multi-view 3D rigs~\cite{dunn2021geometric}, synthetic virtual animals~\cite{bolanos2021three}, and panoptic foundation models such as SuperAnimal~\cite{ye2024superanimal}, made it routine to compress high-speed video into trajectories of anatomical landmarks. A rich ecosystem of downstream behavioral models---including B-SOiD~\cite{hsu2021bsoid}, A-SOiD~\cite{tillmann2024asoid}, VAME~\cite{luxem2022vame}, DeepOF~\cite{miranda2023deepof}, Keypoint-MoSeq~\cite{weinreb2024moseq}, SimBA~\cite{goodwin2024simba}, and natural-language kinematic interfaces such as AmadeusGPT~\cite{ye2023amadeusgpt}---then cemented a two-stage orthodoxy: \emph{first click keypoints to train a pose estimator; then infer behavior from coordinates}.

A parallel pixel-based tradition, led by DeepEthogram~\cite{bohnslav2021deepethogram} and SIPEC~\cite{marks2022sipec}, demonstrated that spatio-temporal networks can classify behaviors directly from raw video without skeletal intermediates, though at the cost of collecting hundreds to thousands of assay-specific human behavior labels for each recording setup. More recently, multimodal vision--language models (VLMs) have disrupted both lineages simultaneously: Kawakita~\cite{kawakita2026keypoint} evaluated $13$ VLMs with self-reported confidence as zero-shot keypoint annotators, while BehaviorVLM~\cite{ke2026behaviorvlm} combined pose-based deep embedded clustering with cluster-level VLM captioning and language-model semantic merging for finetuning-free behavioral analysis.

Automating keypoint clicks or querying cloud VLMs, however, does not resolve the deeper methodological question; it sharpens it. Long after today's specific model weights are superseded, computational ethology must answer a structural question about representation: \textbf{when should we estimate pose at all, and how should laboratories combine sparse keypoints, dense body-part masks, local pixel classifiers, and multimodal reasoning models across multi-hour behavioral cohorts?}

Three routine laboratory assays illustrate why no single representation can suffice:
\begin{enumerate}
  \item \textbf{Context- and morphology-defined behaviors.} Distinguishing \emph{supported rearing} (forepaws braced against an arena wall) from \emph{unsupported rearing} (upright in open space, a classical anxiety phenotype~\cite{sturman2020deep}) depends on animal--wall geometry absent from egocentric skeletons, whereas fine forepaw-to-face \emph{grooming} is severely occluded in monocular overhead skeletons.
  \item \textbf{Apparatus and surgical hardware auditing.} Determining whether an animal carries a cranial electrophysiology headstage, optical fiber tether, or miniscope requires inspecting image structure lying wholly outside any anatomical skeleton.
  \item \textbf{Coat-identical multi-animal social interactions.} During wrestling, mounting, or huddling among visually identical wild-type littermates~\cite{lauer2022multi,sun2021calms21}, single-frame detectors drop occluded subjects or exchange identities, attenuating directional initiator biology---while coat-luminance heuristics collapse whenever subjects share dark fur.
\end{enumerate}

\subsection{Information-Theoretic and \texorpdfstring{$\mathcal{V}$}{V}-Information Foundation}
Let $\mathbf{V}$ denote a behavioral video window and $B$ a target biological variable. Let $\mathbf{P}^{\star} = g^{\star}(\mathbf{V})$ denote the noise-free $K$-keypoint projection of the pixels (so $H(\mathbf{P}^{\star}\mid \mathbf{V})=0$), and let $\hat{\mathbf{P}} = f_{\text{pose}}(\mathbf{V})$ denote its estimated trajectory from a pose tracker. Partition the visual information in $\mathbf{V}$ outside $\mathbf{P}^{\star}$ into three complementary components so that $\mathbf{V} \leftrightarrow (\mathbf{P}^{\star}, \mathbf{A}, \mathbf{M}, \mathbf{O})$ is a lossless re-parameterization: arena and apparatus geometry $\mathbf{A}$, non-skeletal morphology $\mathbf{M}$, and dense occlusion and contact topology $\mathbf{O}$.

\begin{proposition}[Exact Pose Information Bottleneck Decomposition]
\label{prop:dpi}
Under the lossless representation $\mathbf{V} \leftrightarrow (\mathbf{P}^{\star}, \mathbf{A}, \mathbf{M}, \mathbf{O})$, the mutual-information gap between raw video $\mathbf{V}$ and an estimated pose trajectory $\hat{\mathbf{P}}$ decomposes identically as
\begin{equation}
  I(B;\mathbf{V}) - I(B;\hat{\mathbf{P}})
  = \underbrace{I(B;\mathbf{A}\mid \mathbf{P}^{\star})}_{\Delta_{\text{arena}}}
  + \underbrace{I(B;\mathbf{M}\mid \mathbf{P}^{\star},\mathbf{A})}_{\Delta_{\text{morph}}}
  + \underbrace{I(B;\mathbf{O}\mid \mathbf{P}^{\star},\mathbf{A},\mathbf{M})}_{\Delta_{\text{occ}}}
  + \underbrace{\big[I(B;\mathbf{P}^{\star}) - I(B;\hat{\mathbf{P}})\big]}_{\Delta_{\text{est}}}.
  \label{eq:dpi_decomp}
\end{equation}
The structural terms satisfy $\Delta_{\text{arena}}, \Delta_{\text{morph}}, \Delta_{\text{occ}} \ge 0$ unconditionally, and their sum $\Delta_{\text{struct}} := I(B;\mathbf{V}) - I(B;\mathbf{P}^{\star})$ is invariant to the conditioning order of $(\mathbf{A}, \mathbf{M}, \mathbf{O})$. Moreover, whenever the tracker acts as a noisy channel of the true landmarks (the Markov condition $B \to \mathbf{P}^{\star} \to \hat{\mathbf{P}}$), the estimation loss satisfies $\Delta_{\text{est}} \ge 0$ by the Data Processing Inequality~\cite{cover2006information}.
\end{proposition}

\begin{proof}
Since $\mathbf{V}$ and $(\mathbf{P}^{\star}, \mathbf{A}, \mathbf{M}, \mathbf{O})$ determine one another, applying the chain rule of mutual information~\cite{cover2006information} yields
$I(B;\mathbf{V}) = I(B;\mathbf{P}^{\star}) + I(B;\mathbf{A}\mid \mathbf{P}^{\star}) + I(B;\mathbf{M}\mid \mathbf{P}^{\star},\mathbf{A}) + I(B;\mathbf{O}\mid \mathbf{P}^{\star},\mathbf{A},\mathbf{M})$.
Subtracting $I(B;\hat{\mathbf{P}})$ from both sides and adding and subtracting $I(B;\mathbf{P}^{\star})$ produces~\eqref{eq:dpi_decomp}. Non-negativity of conditional mutual information ensures $\Delta_{\text{arena}}, \Delta_{\text{morph}}, \Delta_{\text{occ}} \ge 0$; under $B \to \mathbf{P}^{\star} \to \hat{\mathbf{P}}$, the Data Processing Inequality gives $I(B;\hat{\mathbf{P}}) \le I(B;\mathbf{P}^{\star})$, hence $\Delta_{\text{est}} \ge 0$.
\end{proof}

Each term in Proposition~\ref{prop:dpi} corresponds to a distinct experimental failure mode. The ordering $(\mathbf{A}, \mathbf{M}, \mathbf{O})$ reflects the progressive hierarchy of laboratory annotation: $\Delta_{\text{arena}}$ can be removed only by annotating arena corners or apparatus landmarks per camera rig; $\Delta_{\text{morph}}$ captures fine paw kinematics, cranial implants, and vertical 3D elevation invisible even to calibrated 2D skeletons; $\Delta_{\text{occ}}$ reflects dense contact topology; and $\Delta_{\text{est}}$ captures tracker noise, detector dropouts, and identity switches.

Direct multimodal ingestion is subject to a symmetric bottleneck. Compressing a $25$--$30\,\text{Hz}$ video window $\mathbf{V}_w$ into a downscaled $3\times 3$ contact sheet $\mathbf{G}_w = g_{3\times 3}(\mathbf{V}_w)$ obeys the \emph{spatio-temporal sampling Data Processing Inequality}:
\begin{equation}
  I(B;\,\mathbf{G}_w) \;\le\; I(B;\,\mathbf{V}_w),
  \label{eq:grid_dpi}
\end{equation}
which attenuates both sub-$100\,\text{ms}$ kinematic bursts and fine spatial resolution for small subjects unless mitigated by pose-free dyad zooming or calibrated kinematic telemetry.

Shannon mutual information, however, presumes unbounded computation and infinite training data. Under the \emph{predictive $\mathcal{V}$-information} framework of Xu et al.~\cite{xu2020vinfo}, the information usable by a computationally bounded predictive family $\mathcal{V}$ (satisfying optional ignorance) is
\begin{equation}
  I_{\mathcal{V}}(X \to B) = H_{\mathcal{V}}(B) - H_{\mathcal{V}}(B \mid X),
  \qquad
  H_{\mathcal{V}}(B \mid X) = \inf_{f \in \mathcal{V}} \mathbb{E}\!\left[-\log f[X](B)\right].
  \label{eq:vinfo}
\end{equation}
Unlike Shannon mutual information, $\mathcal{V}$-information does not obey the Data Processing Inequality: a structured projection $X = \phi(\mathbf{V})$ can strictly \emph{increase} usable information ($I_{\mathcal{V}}(\phi(\mathbf{V}) \to B) > I_{\mathcal{V}}(\mathbf{V} \to B)$), and estimating $I_{\mathcal{V}}$ from $N$ labeled windows incurs a finite-sample complexity penalty governed by the capacity of $\mathcal{V}$ relative to $N$. This single principle reconciles two seemingly opposing findings in our experiments: (a) at $N=0$ task-specific behavior labels, a pretrained VLM defines a rich visual family $\mathcal{V}_{\text{VLM}}$ with large $I_{\mathcal{V}_{\text{VLM}}}(\mathbf{G}_w \to B)$; yet (b) when training a lightweight local student $\mathcal{V}_{\text{loc}}$ from only $N=128$ labeled windows on CalMS21, compact $88$-dimensional dyadic pose descriptors generalize far more reliably ($0.781$--$0.825$ Macro-F1) than $2{,}055$-dimensional frozen ResNet-18 pixel embeddings ($0.574$), which overfit cage bedding. Offline distillation from a conformally audited VLM teacher into a compact local student (Annolid's \code{FastPose} and \code{Cutie-BPS v2} modules~\cite{yang2023automated,yang2024annolid}, or a lightweight kinematic or visual ethogram head) transfers frontier $\mathcal{V}$-information into a low-cost local predictor---unifying Learning-to-Defer~\cite{madras2018defer,mozannar2020consistent} with active computational ethology~\cite{tillmann2024asoid}.

\begin{tcolorbox}[insightbox={Core Thesis: Task-Adaptive Routing and Mondrian Conformal Distillation}]
  \small
  No single perception paradigm dominates computational ethology. A principled pipeline should: (1) deploy fast local System-1 perception (\code{Cutie} video-object segmentation~\cite{cheng2024cutie}, mask-touch contact, chirality-free body-part regions, and VLM-bootstrapped \code{FastPose}~\cite{yang2024annolid}) whenever intrinsic kinematics or coat-identical silhouettes suffice; (2) escalate context-rich or ambiguous segments to System-2 VLMs on short pilots ($\le 15$--$30\,\text{min}$), safeguarded by recall-gated telemetry and assay-stratified Mondrian split-conformal calibration on internal \code{thinking\_tokens}; and (3) distill System-2 into local students (optionally reviewing only the top $20\%$ most uncertain windows) for multi-hour cohorts, reducing $100$-hour API expenditure by $>170$--$300\times$ while matching or exceeding $100\%$-human-supervised local pose baselines.
\end{tcolorbox}

\section{Representation-Task Phase Diagram, Positioning, and Methods}

\begin{figure}[t]
  \centering
  \includegraphics[width=\textwidth]{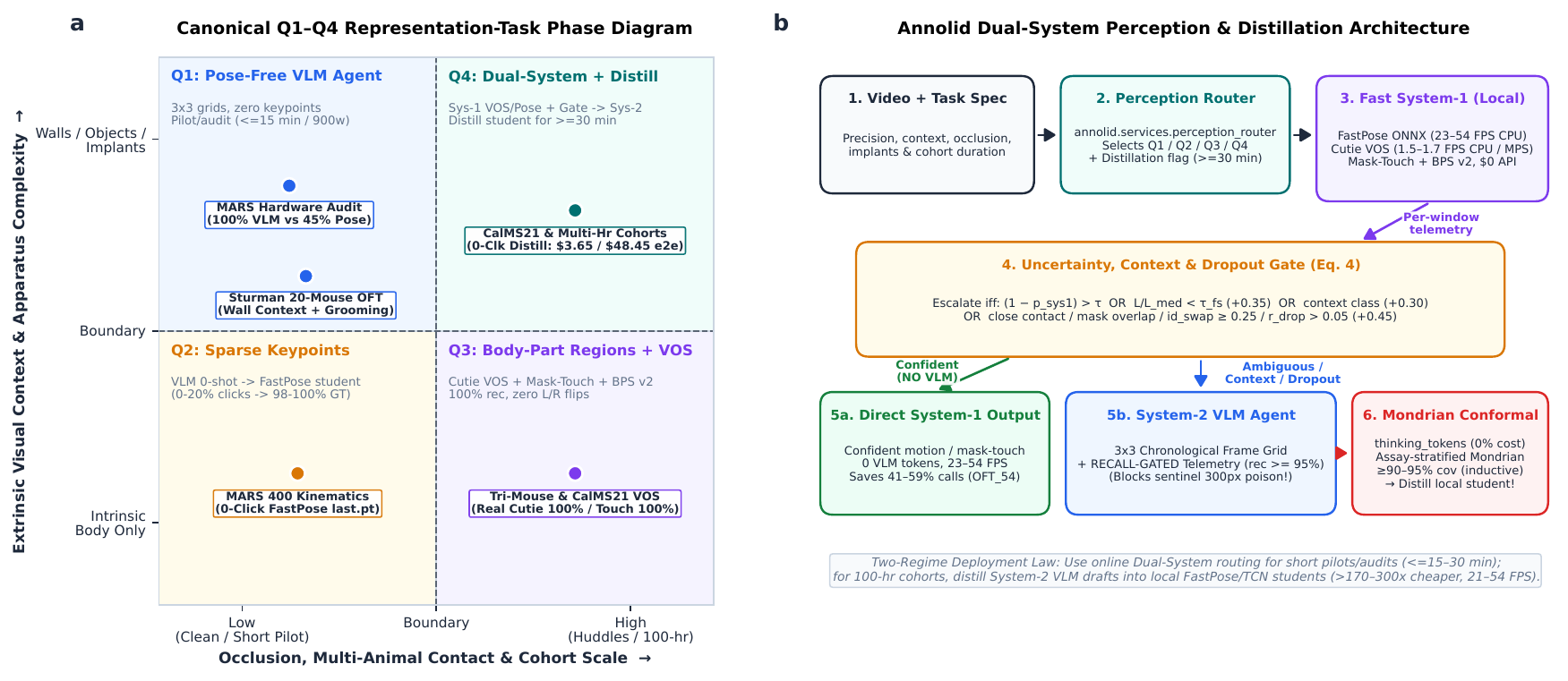}
  \caption{\textbf{Canonical Q1--Q4 Representation-Task Phase Diagram and Annolid Dual-System Conformal Distillation Architecture.} \textbf{(a)} Behavioral perception tasks organize along \emph{occlusion, multi-animal contact, and cohort scale} (horizontal) versus \emph{extrinsic visual context and apparatus complexity} (vertical), mapping all four public benchmarks into Q1--Q4 synchronized verbatim with Table~\ref{tab:paradigms} and \code{annolid/services/perception\_router.py}. \textbf{(b)} Annolid pairs fast local System-1 perception (\code{FastPose} ONNX $23$--$54\,\text{FPS}$ CPU; \code{Cutie} VOS $1.5$--$1.7\,\text{FPS}$ CPU or GPU/MPS accelerated) with an uncertainty and dropout gate (Eq.~\eqref{eq:gate}), recall-gated System-2 VLM reasoning, zero-cost Mondrian conformal auditing via \code{thinking\_tokens}, and offline teacher--student distillation for cohorts $\ge 30\,\text{min}$ ($1{,}800$ windows).}
  \label{fig:phase_arch}
\end{figure}

Figure~\ref{fig:phase_arch}a and Table~\ref{tab:paradigms} formalize the canonical Q1--Q4 taxonomy implemented in \code{annolid/\allowbreak services/\allowbreak perception\_router.py} (including multi-animal \code{coat\_identical} VOS routing) and exposed via \code{PerceptionRouterTool}~\cite{yang2023automated,yang2024annolid}. Table~\ref{tab:positioning} positions Annolid relative to 2021--2026 behavioral perception systems---spanning sparse pose toolkits~\cite{ye2024superanimal,biderman2024lightningpose}, pixel ethogram classifiers~\cite{bohnslav2021deepethogram,marks2022sipec}, active pose learners~\cite{tillmann2024asoid}, natural-language pose interfaces~\cite{ye2023amadeusgpt}, zero-shot VLM keypoint drafters~\cite{kawakita2026keypoint}, and pose-clustered VLM captioning frameworks~\cite{ke2026behaviorvlm}. Rather than committing to points or cloud reasoning alone, Annolid integrates representation routing, coat-identical VOS identity anchoring~\cite{cheng2024cutie}, offline teacher--student distillation, and distribution-free Mondrian conformal error control within one open-source software architecture.

\begin{table}[t]
  \centering
  \caption{\textbf{Canonical Q1--Q4 Behavioral Perception Paradigms Unified in Annolid.} Quadrant numbering, dense-VLM horizon ($\le 15\,\text{min} = 900\text{w}$), and distillation threshold ($\ge 30\,\text{min} = 1{,}800\text{w}$) match Figure~\ref{fig:phase_arch}a and \code{annolid/services/perception\_router.py} verbatim.}
  \label{tab:paradigms}
  \footnotesize
  \renewcommand{\arraystretch}{1.12}
  \setlength{\tabcolsep}{3.5pt}
  \begin{tabularx}{\textwidth}{>{\bfseries\raggedright\arraybackslash}p{1.15in} >{\raggedright\arraybackslash}p{0.96in} >{\raggedright\arraybackslash}p{0.76in} >{\raggedright\arraybackslash}p{0.80in} >{\raggedright\arraybackslash}p{1.05in} >{\raggedright\arraybackslash}X}
    \toprule
    Quadrant (Paradigm) & Representation & Extrinsic Context & ID Stability & Component Throughput & Optimal Role in Lab Workflows \\
    \midrule
    Q1: Pose-Free VLM Agent & $3\times 3$ contact sheets (or zoomed dyad) & Full pixel scene & Visual role ID & $0.6$--$2.2\,\text{FPS}$ (seq.\ VLM) & Short pilot audits ($\le 15\,\text{min}$), apparatus/implant screening, rapid visual behavior prototyping \\
    Q2: Sparse Keypoints (VLM-Bootstrapped) & $K$ 2D landmarks (\code{FastPose}~\cite{yang2024annolid}) & None ($\Delta_{\text{ctx}}$ loss) & Fragile in contact & $23$--$54\,\text{FPS}$ CPU ($80{+}$ MPS) & Sub-cm gait, velocity, and head-angle kinematics on clean/separated rigs ($0$--$20\%$ clicks) \\
    Q3: Body-Part Regions + VOS & Dense masks (\code{Cutie}~\cite{cheng2024cutie} + \code{BPS v2}) & Silhouette / contact & $98.6\%$ IDF1; $100\%$ real VOS & \code{Cutie} $1.5$--$1.7\,\text{FPS}$ CPU (GPU/MPS real-time); head $15.5\,\text{ms}$ & Coat-identical conspecifics (Tri-Mouse), tethered subjects, local mask-touch huddle recovery at $\$0$ \\
    Q4: Dual-System + Conformal Distill & Sys-1 VOS/Pose + gated Sys-2 $\to$ Student & Full on escalated bouts & $98.6\%$ IDF1 + recall gate & $1.0$--$1.5\,\text{FPS}$ online; \textbf{$21$--$54\,\text{FPS}$ / ${>}1\text{k}$ head} & Multi-hour cohorts ($\ge 30\,\text{min}$): recall-gated VLM $\to$ active review $\to$ local student \\
    \bottomrule
  \end{tabularx}
\end{table}

\begin{table}[t]
  \centering
  \caption{\textbf{Positioning Against 2021--2026 Frontier Behavioral Perception Systems.} Annolid uniquely bridges zero-shot VLM reasoning, real coat-identical VOS tracking, zero-click/active local student distillation, and logit-free Mondrian conformal error bounds.}
  \label{tab:positioning}
  \scriptsize
  \renewcommand{\arraystretch}{1.12}
  \setlength{\tabcolsep}{3.0pt}
  \begin{tabularx}{\textwidth}{>{\bfseries\raggedright\arraybackslash}p{1.15in} >{\raggedright\arraybackslash}p{0.92in} c c c c c >{\raggedright\arraybackslash}X}
    \toprule
    Framework & Primary Modality & 0-Click Beh. & Extrinsic Ctx & Coat-Id.\ VOS & Local Distill & Conformal UQ & Distinct Trade-off vs.\ Annolid \\
    \midrule
    DeepLabCut / SLEAP~\cite{mathis2018deeplabcut,pereira2022sleap} & Sparse KPs & No & Manual pts & Partial & N/A & No & Needs manual KPs \& per-camera arena clicks \\
    SuperAnimal / LP~\cite{ye2024superanimal,biderman2024lightningpose} & Panoptic KPs & No & No & No & N/A & Ens.\ std & Strong kinematics; blind to walls/implants \\
    DeepEthogram / SIPEC~\cite{bohnslav2021deepethogram,marks2022sipec} & Raw Pixels & No & Yes & No & N/A & No & High throughput, but needs $10^2$--$10^3$ human labels \\
    A-SOiD / DeepOF~\cite{tillmann2024asoid,miranda2023deepof} & Active Pose & No & Manual pts & No & N/A & No & Efficient active learning, still pose-bound \\
    AmadeusGPT~\cite{ye2023amadeusgpt} & LLM + Pose API & Partial & ROI rules & No & N/A & No & Natural-language rules over pose trajectories \\
    Kawakita (2026)~\cite{kawakita2026keypoint} & $13$ VLMs $\to$ KPs & KPs only & No & No & Pose only & Self-conf & Automates clicking; still pose-only downstream \\
    BehaviorVLM (2026)~\cite{ke2026behaviorvlm} & Pose+DEC+VLM Cap. & Yes & Yes & No & No & No & Pose-clustered VLM captioning/LLM merging; no VOS/conformal distill \\
    \rowcolor{arxivbg}
    Annolid (This Work) & \textbf{Adaptive Q1--Q4} & \textbf{Yes} & \textbf{Yes} & \textbf{Yes} & \textbf{Yes} & \textbf{Mondrian} & \textbf{Task-routed + active local distillation + exact coverage} \\
    \bottomrule
  \end{tabularx}
\end{table}

\subsection{Dual-System Escalation, Recall-Gated Telemetry, and Mondrian Conformal Calibration}
Drawing on dual-process cognition~\cite{kahneman2011thinking}, \code{route\_segments\_dual\_system} assigns each temporal window $w=[t_s,t_e]$ an escalation priority score
\begin{equation}
  \begin{aligned}
    s(w) &= (1 - p_{\text{sys1}})
           + \alpha_{\text{fs}}\,\mathbb{I}\!\left[\tfrac{L_w}{L_{\text{med}}} < \tau_{\text{fs}}\right]
           + \alpha_{\text{ctx}}\,\mathbb{I}[\hat{y}_{\text{sys1}} \in \mathcal{C}_{\text{ctx}}] \\
         &\quad + \alpha_{\text{soc}}\,\mathbb{I}\!\left[d_w < \tau_d \,\lor\, m_{\text{ov}} \ge \tau_{\text{ov}} \,\lor\, s_{\text{id}} \ge 0.25 \,\lor\, r_{\text{drop}} > \tau_{\text{drop}}\right],
  \end{aligned}
  \label{eq:gate}
\end{equation}
where $p_{\text{sys1}} \in [0, 1]$ and $\hat{y}_{\text{sys1}}$ are the System-1 confidence and label, $\mathcal{C}_{\text{ctx}}$ is the set of context-dependent behavior classes, $L_w / L_{\text{med}}$ is the window body length normalized by its session median (foreshortening ratio), $d_w$ is the minimum inter-animal distance, $m_{\text{ov}}$ is the instance-mask overlap ratio, $s_{\text{id}}$ is the identity-swap risk score, and $r_{\text{drop}} = 1 - \text{recall}_w$ is the multi-animal detection dropout rate. Production weights are $(\alpha_{\text{fs}},\alpha_{\text{ctx}},\alpha_{\text{soc}})=(0.35,0.30,0.45)$ with $\tau_{\text{drop}}=0.05$. As documented in \code{perception\_router.py}, the default $\tau_{\text{fs}}=0.72$ suits side-view or strongly foreshortened rearing, whereas strict overhead open-field cameras (where unsupported rearing exhibits median $L_w/L_{\text{med}}=0.992\times$) require session-calibrated thresholds or $\alpha_{\text{fs}}=0$. Whenever System-2 receives structured kinematics (\code{build\_telemetry\_grounded\_behavior\_prompt}), our \emph{Recall-Gated Telemetry Law} suppresses pose distances whenever $\text{recall}_w < 0.95$ and inserts an explicit occlusion notice so sentinel distances never corrupt reasoning.

\paragraph{Assay-Stratified Mondrian Logit-Free Split Conformal Abstention.}
Frontier reasoning VLMs expose an integer reasoning count $u(x) = \text{\code{thinking\_tokens}}(x)$ (which can be fused with verbalized uncertainty $1-\hat{c}(x)$), but generally withhold calibrated class softmax logits. Prior analyses link long reasoning traces to task difficulty and overthinking~\cite{pu2025thoughtterminator,yoon2025reasoning}. We convert this logit-free side-channel into an exact finite-sample guarantee~\cite{vovk2005algorithmic,angelopoulos2023conformal}, implemented in \code{annolid/services/vlm\_benchmark\_kit.py} using exact rational order statistics (\code{fractions.Fraction}, rejecting \code{NaN} inputs) and strictly inductive calibration-only empirical CDF ranks (\code{inductive\_composite\_ranks}) so held-out test groups never leak into calibration quantiles.

Given a black-box classifier $\hat{y} : \mathcal{X} \to \mathcal{Y}$, a scalar uncertainty score $u : \mathcal{X} \to \mathbb{R}$ (larger values indicate greater uncertainty), and calibration pairs $\{(X_i, Y_i)\}_{i \in \mathcal{I}_s}$ of size $n_s = |\mathcal{I}_s|$ within assay stratum $s$, define the nonconformity score
\begin{equation}
  E(x, y) = \begin{cases}
    -\infty & \text{if } \hat{y}(x) = y, \\
    -u(x)   & \text{if } \hat{y}(x) \ne y.
  \end{cases}
  \label{eq:conformal_score}
\end{equation}
Let $k_s := \lceil (n_s + 1)(1 - \alpha) \rceil$, let $\hat{q}_{1-\alpha}^{(s)}$ denote the $k_s$-th smallest element of $\{E(X_i, Y_i)\}_{i \in \mathcal{I}_s}$ (with the convention $\hat{q}_{1-\alpha}^{(s)} := +\infty$ if $k_s > n_s$), set $\tau^{(s)} := -\hat{q}_{1-\alpha}^{(s)}$, and emit the two-tier Mondrian prediction set
\begin{equation}
  C_{\hat{q}}^{(s)}(x) = \begin{cases}
    \{\hat{y}(x)\} & \text{if } u(x) < \tau^{(s)} \;\; (\text{auto-accept}), \\
    \mathcal{Y}    & \text{if } u(x) \ge \tau^{(s)} \;\; (\text{abstain / review}).
  \end{cases}
  \label{eq:conformal_set}
\end{equation}

\begin{proposition}[Exact Finite-Sample Mondrian Coverage without Logits]
\label{prop:conformal}
For any fixed classifier $\hat{y}$, any finite-valued uncertainty score $u$, and any nominal error level $\alpha \in (0, 1)$, the equivalence $y \in C_{\hat{q}}^{(s)}(x) \iff E(x, y) \le \hat{q}_{1-\alpha}^{(s)}$ for~\eqref{eq:conformal_score}--\eqref{eq:conformal_set} holds for every $(x, y) \in \mathcal{X} \times \mathcal{Y}$ (including boundary ties and $\hat{q}_{1-\alpha}^{(s)} \in \{-\infty, +\infty\}$). Consequently, if $\{(X_i, Y_i)\}_{i \in \mathcal{I}_s} \cup \{(X_{\text{test}}, Y_{\text{test}})\}$ are exchangeable conditional on stratum $S = s$, then both stratum-conditional and marginal unreviewed error rates satisfy
\begin{equation}
  \mathbb{P}\!\big(\text{accept} \land \hat{y}(X_{\text{test}}) \ne Y_{\text{test}} \;\big|\; S = s\big) \;\le\; \alpha,
  \label{eq:conformal_guarantee}
\end{equation}
requiring zero access to softmax probabilities.
\end{proposition}

\begin{proof}
If $\hat{y}(x) = y$, then $y \in \{\hat{y}(x)\} \subseteq C_{\hat{q}}^{(s)}(x)$ and $E(x, y) = -\infty \le \hat{q}_{1-\alpha}^{(s)}$ hold unconditionally. If $\hat{y}(x) \ne y$, then $y \in C_{\hat{q}}^{(s)}(x)$ if and only if $C_{\hat{q}}^{(s)}(x) = \mathcal{Y}$, which occurs if and only if $u(x) \ge \tau^{(s)} = -\hat{q}_{1-\alpha}^{(s)}$, equivalently $E(x, y) = -u(x) \le \hat{q}_{1-\alpha}^{(s)}$. In the degenerate extremes, $\hat{q}_{1-\alpha}^{(s)} = -\infty$ implies $\tau^{(s)} = +\infty$ (auto-accept all finite $u(x)$, so $E(x,y) = -u(x) > -\infty$ when wrong), while $\hat{q}_{1-\alpha}^{(s)} = +\infty$ implies $\tau^{(s)} = -\infty$ (abstain on all $x$, so $E(x,y) \le +\infty$). Because the indicator $\mathbb{I}[Y_{\text{test}} \in C_{\hat{q}}^{(s)}(X_{\text{test}})]$ coincides identically with $\mathbb{I}[E(X_{\text{test}}, Y_{\text{test}}) \le \hat{q}_{1-\alpha}^{(s)}]$, standard split-conformal rank exchangeability~\cite{vovk2005algorithmic,angelopoulos2023conformal} yields $\mathbb{P}(Y_{\text{test}} \in C_{\hat{q}}^{(s)}(X_{\text{test}}) \mid S = s) \ge 1 - \alpha$, which is~\eqref{eq:conformal_guarantee}; taking expectations over $S$ gives the marginal bound.
\end{proof}

Stratifying calibration by assay (\code{evaluate\_mondrian\_conformal\_abstention}) prevents cross-assay shifts in reasoning-token scale from inducing silent under-coverage in harder domains (Section~\ref{sec:conformal}). To separate discrete tie penalties on coarse verbalized confidence ($c \in \{0.7, 0.8, 0.9\}$) from intrinsic error-ranking quality, we also evaluate Vovk's~\cite{vovk2005algorithmic} analytical smoothed conformal acceptance probability: letting $n_> := |\{i \in \mathcal{I}_s : E(X_i, Y_i) > -u\}|$ and $n_= := |\{i \in \mathcal{I}_s : E(X_i, Y_i) = -u\}|$ count calibration scores strictly exceeding and tying $-u$, uniform randomized tie-breaking excludes any non-predicted label with exact probability $P_{\text{acc}}(u) = \operatorname{clip}\!\big([\alpha(n_s+1) - n_>] / (n_= + 1),\, 0,\, 1\big)$ (\code{smooth\_ties=True}). Because our empirical audit uses Leave-One-Animal/Video-Out splits where windows within a held-out subject are temporally correlated, we pair conformal coverage checks with cluster-bootstrap intervals across held-out animals and videos.

\subsection{Datasets, Ground-Truth Provenance, and Statistical Protocol}
To avoid single-subject artifacts and teacher-as-ground-truth circularity, we evaluate across four independent public benchmarks alongside our retained \code{OFT\_54} bout-CV pilot:
\begin{itemize}
  \item \textbf{Sturman et al.\ (2020) Open Field Test~\cite{sturman2020deep} (Zenodo \code{3608658} and \code{ETHZ-INS/DLCAnalyzer}).} All $20$ C57BL/6 mice recorded at $25\,\text{FPS}$ across $4$ camera rigs (\code{CAM01}--\code{CAM04}), independently scored by all $3$ human ethologists (\code{Furkan}, \code{Jin}, \code{Oliver}; $5{,}518$ human bouts across \code{Supported}, \code{Unsupported}, \code{Grooming}, and \code{Other}) paired with official DeepLabCut $13$-mouse plus $5$-maze (\code{tl/tr/bl/br/centre}) keypoint trajectories ($11{,}800$ non-overlapping $1\,\text{s}$ windows in $[5\,\text{s}, 595\,\text{s}]$). For visual, VLM, and distillation benchmarks, we extract $N=192$ stratified $3$-rater consensus $1\,\text{s}$ windows ($24$/mouse across $8$ video mice \code{OFT\_12/14/16/38/39/51/52/54}; $48$/class; $183/192=95.3\%$ unanimous $3/3$ agreement) as pose-free background-subtracted dual-view contact sheets.
  \item \textbf{Official CalMS21 Task 1 Test Set~\cite{sun2021calms21} (CaltechDATA \code{10.22002/D1.1991}).} All $19$ official test videos ($262{,}107$ frames; $8{,}727$ $1\,\text{s}$ windows) with official human ethologist annotations (\code{attack}, \code{investigation}, \code{mount}, \code{other}) and MARS $7$-KP dyadic poses for the full identity-swap sweep and real deployed \code{mouse083} rescue, together with $N=160$ balanced official human-GT $1\,\text{s}$ windows ($40$/class) across $5$ full test videos (\code{mouse075/079} male--male attack sessions; \code{mouse080/083/084} male--female mount sessions) for visual, VLM, cross-model, zoomed-dyad, and $5$-fold LOVO distillation.
  \item \textbf{maDLC Tri-Mouse~\cite{lauer2022multi} (Zenodo \code{5851157}).} Three coat-identical wild-type dark mice (\code{mus1--3}) across $8$ video sequences ($112$ multi-animal human-labeled frames; $312$ appearance assignments and $3$ contiguous dense clips totaling $47$ propagated frames / $141$ assignments, $87$ in close contact), evaluated with real Frame-0-seeded neural Cutie VOS with zero per-frame ground-truth resets.
  \item \textbf{Caltech MARS Top-View~\cite{segalin2021mars} (DOI \code{10.22002/D1.2011}).} Official $7$-KP human consensus on $400$ held-out mice (\code{mars\_eval\_400}), $24$ stratified paired mice ($168$ keypoints) for zero-shot compute scaling, $32$ visually audited frames for cranial-implant detection, and $20$ mask-free training frames ($40$ mice) for zero-validation-leakage (\code{last.pt}) \code{FastPose} distillation.
  \item \textbf{Statistical Protocol.} All evaluations enforce strict Leave-One-Mouse-Out (LOMO), Leave-One-Camera-Out (LOCO), or Leave-One-Video-Out (LOVO) isolation. Inference matches the clustering unit of cross-validation (camera-clustered $G=4$ on LOCO and video-clustered $G=5$ on CalMS21 alongside window-level exact McNemar tests), paired with $100$-seed Monte Carlo random-review null distributions ($p_{\text{MC}}$), Phipson--Smyth bootstrap $p$-values, Holm--Bonferroni correction, and $50\times 5$ repeated-CV permutation tests.
\end{itemize}

\section{Experiment 1: Dissecting the Coordinate Bottleneck (\texorpdfstring{$\Delta_{\text{ctx}} = \Delta_{\text{arena}} + \Delta_{\text{morph}}$}{Delta-ctx = Delta-arena + Delta-morph})}

\begin{figure}[t]
  \centering
  \includegraphics[width=\textwidth]{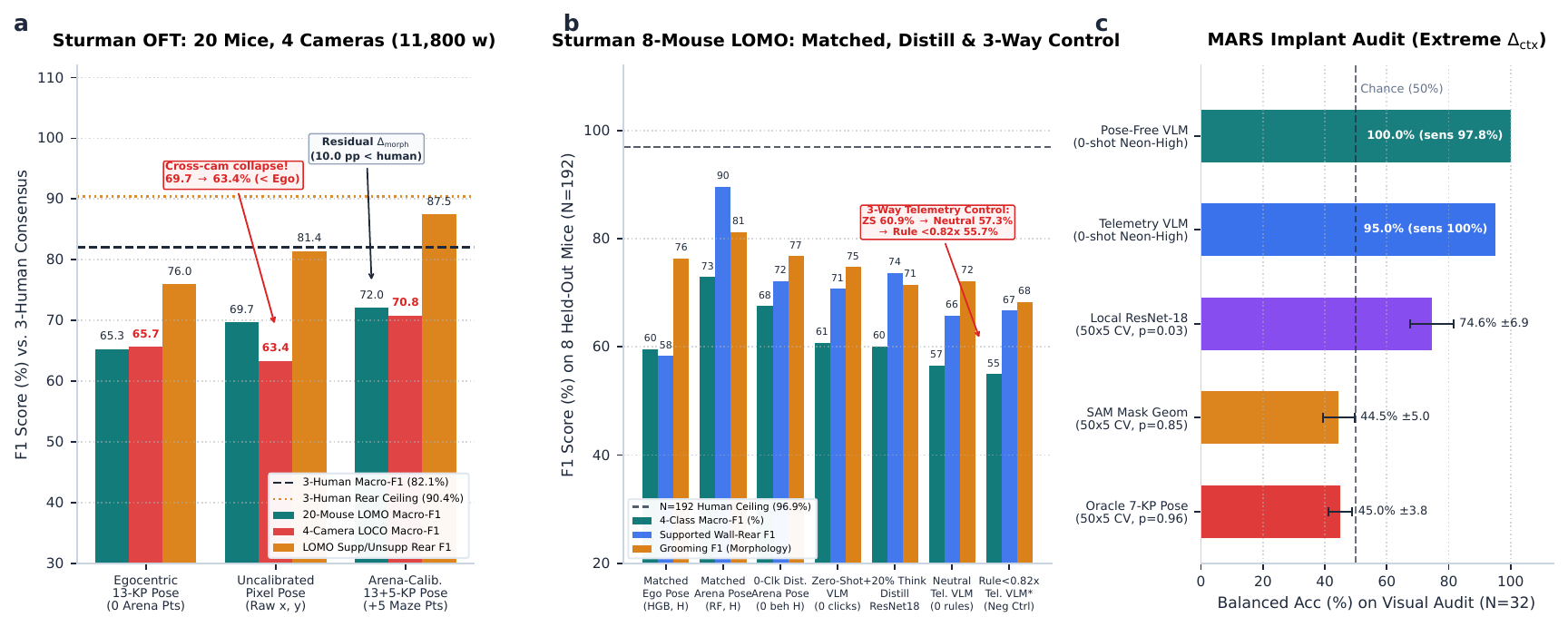}
  \caption{\textbf{Multi-Mouse Dissection of the Coordinate Bottleneck on Sturman et al.\ (2020) OFT and Caltech MARS.} \textbf{(a)} Across all $20$ Sturman mice ($11{,}800$ $1\,\text{s}$ windows, $4$ cameras \code{CAM01--04}, $3$ human ethologists: $82.1\%$ Macro-F1 and $90.4\%$ rearing ceiling), egocentric $13$-KP pose reaches $65.3\%$ LOMO. Uncalibrated raw pixel coordinates memorize camera boxes ($69.7\%$ LOMO) and collapse to $63.4\%$ under $4$-camera LOCO---below egocentric pose ($65.7\%$). Adding $5$ manual arena corners recovers $\Delta_{\text{arena}}$ ($72.0\%$ LOMO) yet leaves a $-10.0\,\text{pp}$ morphological gap ($\Delta_{\text{morph}}$). \textbf{(b)} On $8$ video mice ($N=192$, $96.9\%$ unanimous-3/3 human ceiling, strict $8$-fold LOMO), matched pose families (\code{HGB}/\code{RF}), $0$-behavior-click distilled arena pose ($67.6\%$ M-F1, exceeding its own VLM teacher by $+6.8$ F1), pure \code{thinking\_tokens} active visual distillation ($60.1\%$, $p_{\text{MC}}=0.0495$), and the $3$-way de-confounded telemetry ablation (Zero-Shot $60.9\% \to$ Neutral Telemetry $57.3\% \to$ Heuristic $<0.82\times$ $55.7\%$). \textbf{(c)} Extreme $\Delta_{\text{ctx}}$ boundary on MARS cranial-implant auditing ($N=32$, $50\times 5$ CV): oracle $7$-KP pose remains at chance ($45.0\%, p=0.96$) versus $74.6\%$ local ResNet-18 ($p=0.031$) and $100.0\%$ ($97.8\%$ balanced / $96.9\%$ raw sensitivity) zero-shot VLM.}
  \label{fig:bottleneck}
\end{figure}

\subsection{20-Mouse, 3-Rater Sturman OFT: \texorpdfstring{$\Delta_{\text{arena}}$}{Delta-arena}, Ethological Endpoints, and 3-Way Telemetry Control}
Because Sturman et al.~\cite{sturman2020deep} had $3$ independent human ethologists (\code{Furkan}, \code{Jin}, \code{Oliver}) score $20$ mice across $4$ camera rigs (\code{CAM01--04}) while tracking both $13$ animal keypoints and $5$ arena landmarks (\code{tl, tr, bl, br, centre}), their dataset enables an exact empirical dissection of Proposition~\ref{prop:dpi} (Table~\ref{tab:sturman}, Figure~\ref{fig:bottleneck}a--b):
\begin{enumerate}
  \item \textbf{Human Inter-Rater Ceiling ($20$ Mice).} Pairwise agreement across the $3$ ethologists averages $0.8241$ Macro-F1 ($\kappa=0.7983$) at the frame level and $0.8207$ Macro-F1 ($\kappa=0.7953$; Supported-vs.-Unsupported rearing F1 $=0.9042$) across all $11{,}800$ $1\,\text{s}$ windows.
  \item \textbf{Arena Context Loss ($\Delta_{\text{arena}}$) and Cross-Camera Collapse.} Under strict $20$-fold LOMO CV, egocentric $13$-KP pose achieves $0.6531$ Macro-F1 ($0.7597$ conditional / $0.614$ unfiltered rearing F1), trailing human consensus by $16.8\,\text{pp}$. Appending raw camera coordinates (\code{Uncalibrated Pixel Pose}) raises LOMO Macro-F1 to $0.6965$ by memorizing the $4$ box positions, but collapses to $0.6336$ under $4$-camera LOCO---worse than egocentric pose ($0.6567$; Grooming drops from $0.525$ to $0.384$). Clicking $5$ arena corners per camera (\code{Arena-Calibrated 13+5-KP}) restores LOMO Macro-F1 to $0.7204$ ($0.7082$ LOCO; $0.8745$ conditional rearing F1, $+11.5\,\text{pp}$ over egocentric, mouse-clustered $p_{\text{boot}} < 10^{-3}$). Under camera-clustered $G=4$ LOCO, arena calibration beats egocentric pose on $4/4$ cameras ($+5.13\,\text{pp}$, $95\%$ CI $[+3.74, +6.45]$, exact $G=4$ sign-flip floor $p=0.125$) and beats uncalibrated pixel coordinates on $4/4$ cameras ($+8.29\,\text{pp}$, $95\%$ CI $[+4.03, +13.40]$).
  \item \textbf{Biologically Grounded Ethological Endpoints and $\Delta_{\text{morph}}$.} Per-mouse endpoints across all $20$ LOMO animals confirm that these representation gaps alter downstream biological measurements. Arena calibration lifts per-mouse \code{Supported} time-budget correlation from $r=0.605$ to $0.858$ (bout-count $r=0.566 \to 0.861$, Spearman $\rho=0.933$, MAE halved from $4.00$ to $2.06\,\text{pp}$) and \code{Unsupported} anxiety-rearing time-budget correlation from $r=0.744$ to $0.860$ (bout-count $r=0.522 \to 0.716$). Even with all $18$ keypoints ($13+5$) and $11{,}210$ human training windows, however, pose remains $10.0\,\text{pp}$ below human Macro-F1 and fails to correlate significantly with human per-mouse \code{Grooming} bout counts ($r=0.302, p=0.196$; egocentric $r=0.220, p=0.352$), directly quantifying the residual overhead morphological gap $\Delta_{\text{morph}}$.
  \item \textbf{8-Mouse Video Benchmark ($N=192$), Matched Classifiers, and Prevalence Calibration.} Because $183/192$ ($95.3\%$) stratified windows achieve unanimous $3/3$ rater consensus, the subset's pairwise human ceiling is $96.9\%$ ($0.969$ Macro-F1). Table~\ref{tab:sturman}B evaluates matched classifier families (\code{LogReg}, \code{HGB}, \code{RF}) alongside full-cohort pose and visual baselines. Zero-shot pose-free VLM inference (\code{gemini-4-neon-medium}, $0$ clicks) reaches $60.9\%$ accuracy ($0.608$ Macro-F1; $0.707$ Supported, $0.405$ Unsupported, $0.748$ Grooming), separates wall-contact Supported from open-floor Unsupported rearing at $92.0\%$ ($46/50$; $2$ S$\to$U, $2$ U$\to$S) whenever rearing is detected, and outperforms $19$-mouse \code{HGB} ($0.709$--$0.734$) and matched $168\text{w}$ \code{LogReg} ($0.713$--$0.725$) on Grooming without labels---while class-balanced $168\text{w}$ tree ensembles on pose attain $0.763$--$0.812$ Grooming using $168$ human labels. Crucially, under natural $20$-mouse cohort base rates (\code{Other} $70.7\%$, \code{Supported} $17.0\%$, \code{Unsupported} $9.7\%$, \code{Grooming} $2.5\%$), Bayes prior-weighted raw VLM \code{Grooming} precision drops to $0.188$ (natural F1 $0.302$, versus $0.707$/$0.639$ for $19$-mouse arena pose) and unfiltered rearing F1 is $0.556$ (versus $0.814$), showing that raw zero-shot VLM predictions on rare overhead behaviors require conformal abstention and bout-level post-processing rather than uncalibrated deployment.
  \item \textbf{Student Exceeds Teacher and $100$-Seed Active Review.} Distilling zero-shot VLM labels ($0.608$) into a local \code{Arena-Calibrated Pose} student with zero human behavior clicks lifts held-out Macro-F1 by $+6.8$ points above its own VLM teacher to $68.2\%$ accuracy ($0.676$ Macro-F1; $0.518$ Unsupported, $0.768$ Grooming), recovering $96.9\%$ of $100\%$-human matched \code{LogReg} ($0.697$). On the purely pose-free \code{ResNet-18} visual student ($21.4\,\text{FPS}$ CPU), $0$-click distillation ($0.523$) rises to $0.601$ Macro-F1 ($60.4\%$ accuracy; $0.737$ Supported) with $+20\%$ pure \code{thinking\_tokens} review ($34$ clicks), significantly outperforming $100$-seed Monte Carlo random review ($0.561 \pm 0.022$, $p_{\text{MC}}=0.0495$), whereas tie-diluted composite review ($0.581$) does not reach significance ($p_{\text{MC}}=0.158$).
  \item \textbf{De-Confounded 3-Way Telemetry Control (Negative Result \#5).} Because overhead \code{Unsupported} rears exhibit median $L_w/L_{\text{med}}=0.992\times$ ($91.7\% \ge 0.82\times$; $62.5\% \ge 0.95\times$; only $2.1\% < 0.72\times$), injecting raw egocentric scalars within a strictly neutral prompt containing zero hardcoded thresholds still degraded accuracy by $-3.6\,\text{pp}$ ($60.9\% \to 57.3\%$, $0.565$ M-F1, ECE $0.286 \to 0.337$), shifting $20/20$ ($100\%$) degraded windows into \code{Other} ($7$ Supp, $6$ Unsupp, $7$ Groom). Adding a miscalibrated heuristic rule ($L/L_{\text{med}} < 0.82\times$) compounded the drop by a further $-1.6\,\text{pp}$ to $55.7\%$ ($0.550$ M-F1, \code{Unsupported} $0.290$, ECE $0.355$; $24/26$ degraded windows forced into \code{Other}). This three-way control isolates intrinsic harm from non-separable scalars ($-3.6\,\text{pp}$) from prompt-rule over-anchoring ($-1.6\,\text{pp}$).
\end{enumerate}

\begin{table}[t]
  \centering
  \caption{\textbf{Experiment 1A (Sturman et al.\ OFT, $3$ Human Ethologists):} Full $20$-mouse / $4$-camera pose dissection ($11{,}800\text{w}$, top) and $8$-mouse matched-family, distillation, and $3$-way telemetry benchmark ($N=192$, $96.9\%$ unanimous-3/3 human ceiling, $8$-fold LOMO, bottom).}
  \label{tab:sturman}
  \footnotesize
  \renewcommand{\arraystretch}{1.10}
  \setlength{\tabcolsep}{5.0pt}
  \begin{tabular}{@{}l r r r r r r@{}}
    \toprule
    \multicolumn{7}{@{}l}{\textbf{A. All $20$ Mice ($11{,}800$ $1\,\text{s}$ Windows, $4$ Cameras; $3$-Rater Ceiling $=82.1\%$ M-F1 / $90.4\%$ Rear)}} \\
    Pose Representation (Split) & M-F1 & Rear & Unf-R & Supp & Unsupp & Groom \\
    \midrule
    Egocentric $13$-KP (20m LOMO) & $65.3\%$ & $76.0\%$ & $61.4\%$ & $72.8\%$ & $50.1\%$ & $50.3\%$ \\
    Uncalib.\ Pixel $13$-KP (20m LOMO) & $69.7\%$ & $81.4\%$ & $68.0\%$ & $80.7\%$ & $55.3\%$ & $52.5\%$ \\
    \rowcolor{arxivwarnbg}
    Uncalib.\ Pixel $13$-KP (4-Cam LOCO) & $63.4\%$ & $73.0\%$ & $62.5\%$ & $71.6\%$ & $53.3\%$ & $38.4\%$ \\
    Arena-Calib.\ $13{+}5$-KP (20m LOMO) & $\best{72.0\%}$ & $\best{87.5\%}$ & $\best{72.9\%}$ & $87.3\%$ & $58.4\%$ & $\best{52.3\%}$ \\
    Arena-Calib.\ $13{+}5$-KP (4-Cam LOCO) & $70.8\%$ & $84.2\%$ & $74.8\%$ & $\best{88.3\%}$ & $\best{61.3\%}$ & $41.4\%$ \\
    \midrule
    \multicolumn{7}{@{}l}{\textbf{B. $8$ Video Mice ($N=192$ Windows, $95.3\%$ Unanimous $3/3$, Ceiling $=96.9\%$; $8$-Fold LOMO)}} \\
    Method (Labels / Classifier) & Acc & M-F1 & Rear & Supp & Unsupp & Groom \\
    \midrule
    Matched Ego Pose ($168\text{w}$ H, LR/HGB) & $64.1 / 59.9$ & $64.5 / 59.6$ & $71.8 / 59.2$ & $69.6 / 58.3$ & $54.4 / 44.9$ & $71.3 / 76.3$ \\
    Matched Arena Pose ($168\text{w}$ H, LR/RF) & $69.8 / 72.9$ & $69.7 / 72.9$ & $81.1 / 80.4$ & $84.0 / 89.6$ & $59.0 / 54.7$ & $72.5 / \best{81.2}$ \\
    19-Mouse Ego Pose ($11{,}210\text{w}$ H, HGB) & $73.4\%$ & $73.0\%$ & $77.0\%$ & $82.4\%$ & $60.0\%$ & $73.4\%$ \\
    19-Mouse Arena Pose ($11{,}210\text{w}{+}5\text{pt}$) & $\best{77.6\%}$ & $\best{77.3\%}$ & $\best{87.6\%}$ & $\best{91.8\%}$ & $\best{71.0\%}$ & $70.9\%$ \\
    Sup.\ Local ResNet-18 ($168\text{w}$ H, LR) & $64.6\%$ & $64.5\%$ & $75.3\%$ & $78.0\%$ & $52.6\%$ & $73.1\%$ \\
    \midrule
    \rowcolor{arxivbg}
    Zero-Shot VLM (\code{med}, \textbf{$0$ clicks}) & $60.9\%$ & $60.8\%$ & $62.1\%$ & $70.7\%$ & $40.5\%$ & $74.8\%$ \\
    0-Clk Distill Arena Pose ($0$ beh.\ H)* & $\best{68.2\%}$ & $\best{67.6\%}$ & $66.5\%$ & $72.1\%$ & $51.8\%$ & $76.8\%$ \\
    0-Clk Distill ResNet-18 ($0$ H, LR) & $52.6\%$ & $52.3\%$ & $52.8\%$ & $53.7\%$ & $36.6\%$ & $72.7\%$ \\
    \rowcolor{arxivbg}
    +20\% Think-Only Active ($34$ H, LR) & $60.4\%$ & $60.1\%$ & $66.6\%$ & $73.7\%$ & $42.3\%$ & $71.4\%$ \\
    +20\% Random ($100$-seed MC, $34$ H) & $56.2\pm 2.2$ & $56.1\pm 2.2$ & --- & --- & --- & --- \\
    Neutral Ego Tel.\ VLM ($0$ rules) & $57.3\%$ & $56.5\%$ & $52.0\%$ & $65.7\%$ & $31.9\%$ & $72.1\%$ \\
    Rule $<0.82\times$ Tel.\ VLM (Neg.\ Ctrl) & $55.7\%$ & $55.0\%$ & $50.6\%$ & $66.7\%$ & $29.0\%$ & $68.3\%$ \\
    \bottomrule
  \end{tabular}
  \\[3pt]
  {\scriptsize *0-Click Distill Arena Pose uses $0$ human behavior labels given $13{+}5$ DLC keypoints.}
\end{table}

\paragraph{Consistency with \code{OFT\_54} Pilot.}
These multi-mouse findings corroborate our leak-free bout-grouped $4$-fold CV pilot on \code{OFT\_54} ($N=32$ windows / $19$ bouts against the \code{neon-xhigh} teacher), where bounding-box kinematics ($50.0\%, 0\%$ rearing) and RLE masks ($53.1\%, 16.7\%$ rearing) trailed zero-shot VLM inference ($65.6\%$--$68.8\%, 75.0\%$ rearing), while nested bout-CV dual-system routing saved $50.0\%$ of calls ($62.1\%$ thinking tokens) at $71.9\%$ accuracy.

\subsection{Extreme \texorpdfstring{$\Delta_{\text{ctx}}$}{Delta-ctx}: Cranial Hardware Invisibility (Caltech MARS)}
When the biological attribute lies strictly outside the animal's skeleton, the Data Processing Inequality becomes absolute. Across $32$ visually audited full-resolution ($1024\times 570$) MARS frames ($22$ implanted, $10$ untethered---exposing $18/32$ misbucketed entries in Annolid's internal \code{frame\_idx >= 10000} sampling heuristic; official MARS provides no implant labels), Figure~\ref{fig:bottleneck}c isolates the boundary:
\begin{itemize}
  \item \textbf{Oracle Human $7$-KP Pose ($50\times 5$ CV):} $45.0\% \pm 3.8\%$ balanced accuracy ($1{,}000$-shuffle permutation $p = 0.964$); \textbf{SAM~2.1~\cite{ravi2025sam2} Mask Geometry:} $44.5\% \pm 5.1\%$ ($p=0.845$)---statistically indistinguishable from random chance.
  \item \textbf{Supervised Local \code{ResNet-18} Pixel Probe ($50\times 5$ CV, $40.5\,\text{ms/f}$ CPU):} $82.1\% \pm 5.4\%$ accuracy, $74.6\% \pm 6.9\%$ balanced accuracy, and $\text{AUROC}=0.849$ ($p=0.031$), demonstrating that pixel access breaks the coordinate bottleneck at $25\,\text{FPS}$ once labeled examples are available.
  \item \textbf{Zero-Shot Pose-Free VLM (\code{neon-high}):} $100.0\%$ ($32/32$, $95\%$ CI $[89.3\%, 100.0\%]$; exact McNemar $p=0.0005$ versus pose), retaining $97.8\%$ balanced ($96.9\%$ raw, $31/32$) accuracy under a conservative sensitivity analysis that flips the single visually ambiguous frame (\code{MARS\_top\_00864.jpg}), while telemetry-grounded VLM rises from $95.0\%$ balanced ($96.9\%$ raw) to $100.0\%$.
\end{itemize}

\section{Experiment 2: Identity-Swap Distortion, Coat-Identical VOS, and Social Distillation}

\begin{figure}[t]
  \centering
  \includegraphics[width=\textwidth]{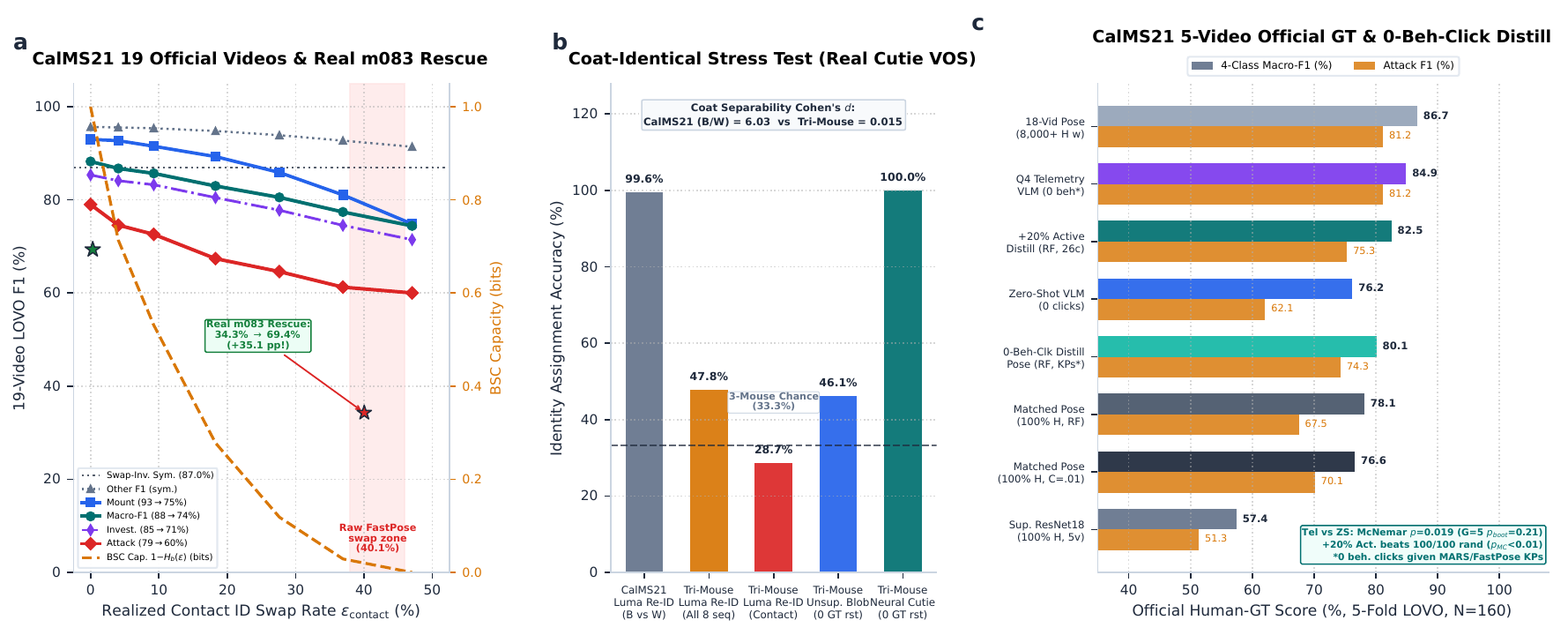}
  \caption{\textbf{Official CalMS21 Task 1 ($19$ Videos / $262{,}107$ Frames), Real Frame-0 Cutie VOS on \code{maDLC Tri-Mouse}, and $5$-Video Official-GT Distillation.} \textbf{(a)} Strict $19$-fold LOVO F1 curves on official human labels against realized contact swap rate $\varepsilon_{\text{contact}}$, with BSC capacity $1 - H_b(\varepsilon_{\text{contact}})$ plotted on the secondary right y-axis (bits) and swap-invariant symmetric-only LOVO shown dotted ($87.0\%$): clean-trained directed \code{attack} ($79 \to 60\%$) and \code{mount} ($93 \to 75\%$) degrade sharply, while real deployed \code{mouse083} \code{FastPose} collapses to $34.3\%$ (\code{Mount} $0\%$) and \code{Cutie} ID Guard rescues $+35.1\,\text{pp}$ to $69.4\%$. \textbf{(b)} Coat-identical stress test on \code{maDLC Tri-Mouse} ($\text{Cohen's } d=0.015$ vs.\ CalMS21 $6.03$): luminance Re-ID falls from $99.6\% \to 47.8\%$ overall ($28.7\%$ contact) and unsupervised blob tracking stalls at $46.1\%$, whereas real Frame-0 neural Cutie VOS (zero GT resets) maintains $100.0\%$ ($141/141$, $0$ IDSW). \textbf{(c)} Official $5$-video human-GT benchmark ($N=160$, $5$-fold LOVO): Q4 Telemetry VLM reaches $84.9\%$ Macro-F1 ($81.2\%$ Attack; McNemar $p=0.019$, $G=5$ $p_{\text{boot}}=0.215$), $0$-behavior-click distilled RF attains $80.1\%$, and $+20\%$ active review reaches $80.3\%$ (LR, beating $100/100$ random draws $p_{\text{MC}}<0.01$) and $82.5\%$ (RF).}
  \label{fig:calms21}
\end{figure}

\subsection{The \texorpdfstring{$\text{BSC}(\varepsilon_{\text{contact}})$}{BSC(eps-contact)} Law and Real \texorpdfstring{\code{mouse083}}{mouse083} Official-GT Rescue}
In dyadic social neuroscience, directional resident-versus-intruder dominance is quantified by the initiator asymmetry index
$\mathcal{A}_{\text{init}} := (N_{\text{res}\to\text{int}} - N_{\text{int}\to\text{res}}) / N \in [-1, +1]$,
where $N := N_{\text{res}\to\text{int}} + N_{\text{int}\to\text{res}} > 0$ denotes the total count of directed contact events and $Z_t \in \{+1, -1\}$ denotes the true initiator role of event $t$ (so $\mathcal{A}_{\text{init}}^{\star} = N^{-1}\sum_{t=1}^N Z_t$).

\begin{proposition}[Identity-Swap Attenuation and Channel Capacity]
\label{prop:bsc}
Let $W_t \in \{0, 1\}$ indicate whether a tracker swaps resident and intruder identities on contact event $t$, yielding observed sign $\hat{Z}_t = (1 - 2W_t)Z_t$ while preserving the total contact count $N$. Whenever identity swaps are role-symmetric, $\mathbb{P}(W_t = 1 \mid Z_t) = \varepsilon_{\text{contact}} \in [0, 1/2]$, the expected observed asymmetry attenuates linearly (even when swaps occur in temporally correlated bursts):
\begin{equation}
  \mathbb{E}\!\left[\hat{\mathcal{A}}_{\text{init}}\right] = (1 - 2\varepsilon_{\text{contact}})\mathcal{A}_{\text{init}}^{\star},
  \qquad
  C(\varepsilon_{\text{contact}}) = 1 - H_b(\varepsilon_{\text{contact}}),
  \label{eq:bsc}
\end{equation}
where $H_b(p) := -p\log_2 p - (1-p)\log_2(1-p)$ is the binary entropy function and $C(\varepsilon_{\text{contact}})$ (bits per contact frame) is the Shannon capacity of the memoryless binary symmetric channel $\text{BSC}(\varepsilon_{\text{contact}})$~\cite{cover2006information}.
\end{proposition}

\begin{proof}
Conditional on $Z_t$, $\mathbb{E}[\hat{Z}_t \mid Z_t] = \big[(1 - \varepsilon_{\text{contact}})(+1) + \varepsilon_{\text{contact}}(-1)\big] Z_t = (1 - 2\varepsilon_{\text{contact}}) Z_t$. Because the denominator $N$ is invariant under label exchanges, linearity of expectation over $t = 1, \dots, N$ yields the attenuation identity in~\eqref{eq:bsc} without requiring independence across $t$. Under memoryless swaps, the binary role channel is $\text{BSC}(\varepsilon_{\text{contact}})$, whose Shannon capacity is $1 - H_b(\varepsilon_{\text{contact}})$ bits.
\end{proof}

We verify Proposition~\ref{prop:bsc} across both all $19$ official CalMS21 test videos and real deployed tracker trajectories:
\begin{enumerate}
  \item \textbf{All $19$ Official CalMS21 Test Videos ($262{,}107$ Frames / $8{,}727$ Windows) and Swap-Invariant Control.} Sweeping realized contact swaps $\varepsilon_{\text{contact}} \in [0, 0.471]$ on a $19$-fold LOVO clean-trained directed pose classifier (Figure~\ref{fig:calms21}a) leaves symmetric \code{other} nearly unchanged ($0.957 \to 0.914$) while severely degrading directed \code{attack} ($0.790 \to 0.600$, $-19.0\,\text{pp}$), \code{mount} ($0.930 \to 0.748$, $-18.2\,\text{pp}$), \code{investigation} ($0.854 \to 0.714$), and $4$-class Macro-F1 ($0.8825 \to 0.7442$). Training an explicit swap-invariant symmetric-only $19$-fold LOVO classifier retains $0.8698$ Macro-F1 (\code{attack} $0.780$, \code{mount} $0.925$) even at zero identity bits---demonstrating that identity-free proximity suffices for \emph{undirected} presence, whereas clean-trained directed classifiers suffer feature inversions and swap-boundary velocity spikes, and directional initiator biology ($\mathcal{A}_{\text{init}}$) decays strictly as $1 - 2\varepsilon_{\text{contact}}$.
  \item \textbf{Real Deployed \code{mouse083} Tracker Rescue Against Official Human GT ($4{,}881$ Frames).} Evaluating Annolid's actual per-frame \code{FastPose}~\cite{yang2024annolid} trajectories through the held-out $18$-video LOVO classifier against official CalMS21 human labels (eliminating proxy circularity) exposes severe real-world collapse: whereas clean official MARS GT pose achieves $0.9001$ Macro-F1 (\code{Invest} $0.850$, \code{Mount} $0.889$, \code{Other} $0.962$), unlinked \code{fastpose\_raw} ($40.05\%$ contact swaps, $92.3\%$ dual-mouse detection) collapses to $0.3429$ Macro-F1 (\code{Invest} $0.208$, \code{Mount} $0.000$, \code{Other} $0.821$) and attenuates resident-initiated anogenital sniffing $9.0\times$ ($\mathcal{A}^{\star}=+0.787 \to -0.087$). Anchoring tracks with real \code{Cutie} VOS ID Guard~\cite{cheng2024cutie} (\code{fastpose\_cutie\_rescued}, cutting contact swaps from $40.05\%$ to $0.32\%$) rescues $+35.1\,\text{pp}$ official human-GT Macro-F1 to $0.6935$ (\code{Invest} $0.736$, \code{Mount} $0.417$, \code{Other} $0.928$) and restores $+0.818$ initiator asymmetry. The residual gap to $0.9001$ (\code{Mount} $0.417$ versus $0.889$) arises directly from the $7.4\%$ tight-mount keypoint dropouts, which our $3$-line $5\,\text{px}$ \code{Cutie} mask-touch fallback ($99.90\%$ dual-mask recall, $4{,}876/4{,}881$ frames) resolves locally at $\$0$, lifting $4{,}881$-frame Huddle F1 from $40.0\%$ to $77.7\%$ ($100.0\%$ on $21/21$ audited windows), while recall-gated telemetry cures sentinel $300\,\text{px}$ dropout poisoning on the same $21$ windows ($76.2\% \to 90.5\%$, Huddle F1 $66.7\% \to 92.3\%$; contradiction \code{thinking\_tokens} $\text{AUROC}=0.850$).
\end{enumerate}

\subsection{Why Cutie VOS Is Indispensable: Real Frame-0 Neural Tracking on Coat-Identical \texorpdfstring{\code{maDLC Tri-Mouse}}{maDLC Tri-Mouse}}
Because CalMS21 pairs a black resident (mean gray $40.4\pm 11.5$) with a white intruder ($209.2\pm 37.8$, $\text{Cohen's } d = 6.03$ across $976$ sampled \code{mouse083} frames), a trivial $3$-line ROI luminance rule attains $99.6\%$ global ($98.4\%$ close-contact) accuracy on CalMS21. To test whether neural VOS genuinely matters outside high-contrast dyads, we evaluate five tracking regimes on \textbf{maDLC Tri-Mouse}~\cite{lauer2022multi} ($3$ coat-identical wild-type dark mice \code{mus1--3}; coat luminance $41.3\pm 5.2$, $41.4\pm 4.8$, and $39.2\pm 5.1$; $\text{Cohen's } d = 0.015$ between \code{mus1} and \code{mus2}, $402\times$ smaller than CalMS21; Figure~\ref{fig:calms21}b):
\begin{itemize}
  \item \textbf{Single-Frame Appearance Re-ID Fails.} Across all $8$ sequences ($312$ assignments), ROI luminance Re-ID falls to $47.8\%$ $[42.3\%, 53.3\%]$ ($41.7\%$ for $16$-bin histograms), and during close-contact frames ($<110\,\text{px}$, $87$ assignments) drops to $28.7\%$---below $33.3\%$ random chance.
  \item \textbf{Unsupervised Pixel-Blob + Hungarian Tracker (Frame-0 Seed, Zero GT Resets).} Foreground blob tracking (connected components with $k$-means splitting) across three contiguous dense clips (\code{videocompressed11short} \code{f56--66}, \code{f380--419}; \code{videocompressed06short} \code{f0--53}; $47$ propagated frames / $141$ assignments) stalls at $46.1\%$ ($11$ ID switches; $58.6\%$ in close contact) as dark silhouettes merge into a single foreground region.
  \item \textbf{Real Frame-0-Seeded Neural \code{Cutie} VOS (\code{CutieEngine} + \code{cutie-sam3-bodyparts.pth}, Zero GT Resets).} Seeded \emph{once} on each clip's first frame and propagated autonomously at $1.74\,\text{FPS}$ CPU with zero per-frame keypoint inputs or resets, real neural \code{Cutie} achieves $100.0\%$ $[97.3\%, 100.0\%]$ ($141/141$) direct keypoint-in-mask identity accuracy, $0$ ID switches, and $0.849$ mean mask IoU across all $29$ consecutive close-contact frames ($87/87$ assignments)---matching the Oracle GT-Keypoint Centroid Hungarian upper bound ($100.0\%$) without per-frame keypoints. This establishes the operational necessity of Q3 for coat-identical multi-animal cohorts.
\end{itemize}

\subsection{Official CalMS21 5-Video Zero-Behavior-Click Distillation, Cross-Model, and Zoomed-Dyad Ablations}
Evaluating directly against official CalMS21 human ethologist labels across $5$ full test videos ($N=160$ balanced $1\,\text{s}$ windows; strict $5$-fold LOVO across $2$ male--male attack videos and $3$ male--female mount videos; Table~\ref{tab:calms21_5v} and Figure~\ref{fig:calms21}c) tests Q4 telemetry fusion and offline distillation end-to-end, carefully distinguishing $0$ \emph{behavior} clicks (given MARS/FastPose keypoints) from $0$ pose clicks:
\begin{itemize}
  \item \textbf{Zero-Shot VLM vs.\ Local Pixel Baselines.} With $0$ behavior clicks and $0$ pose inputs, full-cage \code{gemini-4-neon-medium} achieves $76.9\%$ accuracy ($0.762$ Macro-F1; \code{mount} $0.795$, \code{other} $0.938$), outperforming both $100\%$-human full-cage \code{ResNet-18} ($57.5\%$, $0.574$) and pose-free pair-crop \code{ResNet-18 + Farneback optical flow} ($41.2\%$ PCA+LR / $35.0\%$ HGB, $34.8\,\text{FPS}$ CPU), whose frozen ImageNet embeddings overfit crop scale and bedding texture from $4$ training videos---matching the finite-sample $\mathcal{V}$-information advantage of compact $88$-d pose predicted by~\eqref{eq:vinfo}.
  \item \textbf{Telemetry Fusion (Window-Level and Video-Clustered Inference).} Injecting verified dyadic kinematics lifts VLM accuracy to $85.0\%$ ($0.849$ Macro-F1; \code{attack} $0.812$, tying $8{,}000+$-window $18$-video supervised pose) at $0$ behavior clicks (window-level exact McNemar $p=0.0192$, $20$ fixed versus $7$ broken). Under video-clustered inference ($G=5$ videos), the $+8.1\,\text{pp}$ gain concentrates in attack-rich \code{mouse079} ($+30.6\,\text{pp}$) and \code{mouse075} ($+8.3\,\text{pp}$, versus $+3.3, 0.0, -6.7\,\text{pp}$ on mount sessions), yielding a wide $G=5$ cluster $95\%$ CI of $[-2.1, +20.8]\,\text{pp}$ ($p_{\text{boot}}=0.215$, exact sign-flip $p=0.375$).
  \item \textbf{Matched-Classifier Distillation and $100$-Seed Active Review.} Across all four matched classifier families (\code{LogReg} $C=0.1$, tuned \code{LogReg} $C=0.01$, \code{HGB}, and \code{RandomForest}, Table~\ref{tab:calms21_5v}), distilling Q4 VLM labels into an $88$-d local pose student ($>1{,}000\,\text{FPS}$ head) with $+20\%$ uncertainty-guided active review ($26$ clicks) matches or exceeds $100\%$-human matched pose in every model class---peaking at $82.5\%$ ($0.825$ Macro-F1) with Random Forest ($+4.4$ F1 over $100\%$-human RF $0.781$; $0$-behavior-click RF alone reaches $80.1\%$). Against $100$-seed Monte Carlo random $20\%$ review, uncertainty-guided review beats $100/100$ random draws at $C=0.1$ ($0.803$ versus $0.742 \pm 0.020$, $+6.0$ F1, $p_{\text{MC}}=0.0099$) and $99/100$ draws at tuned $C=0.01$ ($0.773$ versus $0.738 \pm 0.017$, $p_{\text{MC}}=0.0198$).
  \item \textbf{Cross-Model, Fast-Tier, and Pose-Free Zoomed-Dyad Ablations ($N=64$ Stratified Slice).} On paired $32$-window slices ($32$ Sturman plus $32$ CalMS21): (1) pose-free unsupervised zoomed dyad grids (\code{neon-medium}, $0$ pose, $0$ telemetry) raise CalMS21 \code{attack} F1 by $+19.0\,\text{pp}$ ($0.667 \to 0.857$, matching telemetry) and \code{mount} F1 by $+9.1\,\text{pp}$ ($0.842 \to 0.933$) while reducing thinking tokens by $18\%$ ($896 \to 731$, Macro-F1 $0.833 \to 0.851$, $\text{AUROC}_{\text{think}}=0.904$), confirming that full-cage spatial downsampling rather than absent keypoints drove much of the zero-shot \code{attack} deficit (Eq.~\eqref{eq:grid_dpi}); (2) the fast reasoning tier (\code{gemini-4-neon-low}) cuts thinking tokens $2.2$--$3.1\times$ ($506$ Sturman, $355$ CalMS21) while preserving accuracy ($59.4\%$ versus $56.2\%$ Sturman; $90.6\%$ versus $87.5\%$ CalMS21) and \code{thinking\_tokens} AUROC ($0.770$--$0.775$); and (3) cross-family \code{claude-opus-5-5-high} reaches $81.2\%$ ($0.807$ M-F1, $0.933$ \code{attack} F1, $7.6\,\text{s}$ latency) on CalMS21 telemetry while exposing $0$ thinking tokens ($\text{AUROC}_{\text{think}}=0.500$), where Annolid cleanly falls back to verbalized \code{self\_conf} ($\text{AUROC}=0.853$).
\end{itemize}

\begin{table}[t]
  \centering
  \caption{\textbf{Experiment 2C (Official CalMS21 Task 1, $5$ Test Videos, $N=160$, Strict $5$-Fold LOVO):} Direct evaluation against official human labels across matched classifier families and $100$-seed MC random review. Asterisks (*) denote $0$ human \emph{behavior} clicks given MARS/FastPose keypoints.}
  \label{tab:calms21_5v}
  \footnotesize
  \renewcommand{\arraystretch}{1.10}
  \setlength{\tabcolsep}{5.0pt}
  \begin{tabular}{@{}l r r r r r r@{}}
    \toprule
    Method (Behavior Labels / Head) & Acc & M-F1 & Atk & Inv & Mnt & Oth \\
    \midrule
    18-Vid Official Pose ($8{,}000{+}\text{w}$ H, HGB) & $\best{86.9\%}$ & $\best{86.7\%}$ & $\best{81.2\%}$ & $\best{83.2\%}$ & $\best{87.2\%}$ & $\best{95.2\%}$ \\
    Matched Pose ($128\text{w}$ H, LR $C{=}0.1 / 0.01$) & $73.8 / 76.2$ & $74.1 / 76.6$ & $60.8 / 70.1$ & $75.6 / 72.3$ & $66.7 / 72.1$ & $93.3 / 91.9$ \\
    Matched Pose ($128\text{w}$ H, HGB / RF) & $71.9 / 78.1$ & $72.3 / 78.1$ & $56.8 / 67.5$ & $64.3 / 72.9$ & $78.5 / 79.5$ & $89.5 / 92.5$ \\
    Sup.\ Local ResNet-18 (Full / Pair-Crop) & $57.5 / 41.2$ & $57.4 / 39.9$ & $51.3 / 20.7$ & $48.8 / 36.4$ & $61.2 / 37.4$ & $68.3 / 65.1$ \\
    \midrule
    Zero-Shot VLM ($0$ clicks, $0$ pose) & $76.9\%$ & $76.2\%$ & $62.1\%$ & $69.4\%$ & $79.5\%$ & $93.8\%$ \\
    \rowcolor{arxivbg}
    \textbf{Q4 Telemetry VLM ($0$ beh.\ clicks*)} & $\best{85.0\%}$ & $\best{84.9\%}$ & $\best{81.2\%}$ & $80.9\%$ & $84.6\%$ & $92.9\%$ \\
    \midrule
    0-Beh-Clk Distill Pose (LR $C{=}0.1 / 0.01$)* & $75.0 / 73.8$ & $74.9 / 74.2$ & $66.7 / 68.4$ & $69.8 / 69.9$ & $70.6 / 65.1$ & $92.5 / 93.3$ \\
    \rowcolor{arxivbg}
    \textbf{0-Beh-Clk Distill Pose (HGB / RF)*} & $79.4 / 80.0$ & $79.3 / 80.1$ & $75.4 / 74.3$ & $75.3 / 72.5$ & $75.3 / 81.0$ & $91.4 / 92.5$ \\
    +20\% Random ($100$-seed MC, LR $C{=}0.1$) & $74.3\pm 2.0$ & $74.2\pm 2.0$ & --- & --- & --- & --- \\
    \rowcolor{arxivbg}
    \textbf{+20\% Active Pose (LR $C{=}0.1 / 0.01$, $26$ H)} & $80.0 / 76.9$ & $80.3 / 77.3$ & $76.1 / 72.0$ & $78.6 / 75.6$ & $72.9 / 69.7$ & $93.3 / 91.9$ \\
    \rowcolor{arxivbg}
    \textbf{+20\% Active Pose (HGB / RF, $26$ H)} & $80.0 / \best{82.5}$ & $80.0 / \best{82.5}$ & $73.7 / 75.3$ & $75.6 / 78.6$ & $79.5 / \best{82.5}$ & $91.1 / 93.7$ \\
    \bottomrule
  \end{tabular}
\end{table}

\section{Experiment 3: When Pose \emph{Is} Needed---Zero-Shot Bootstrapping and Body-Part Regions}

\begin{figure}[t]
  \centering
  \includegraphics[width=\textwidth]{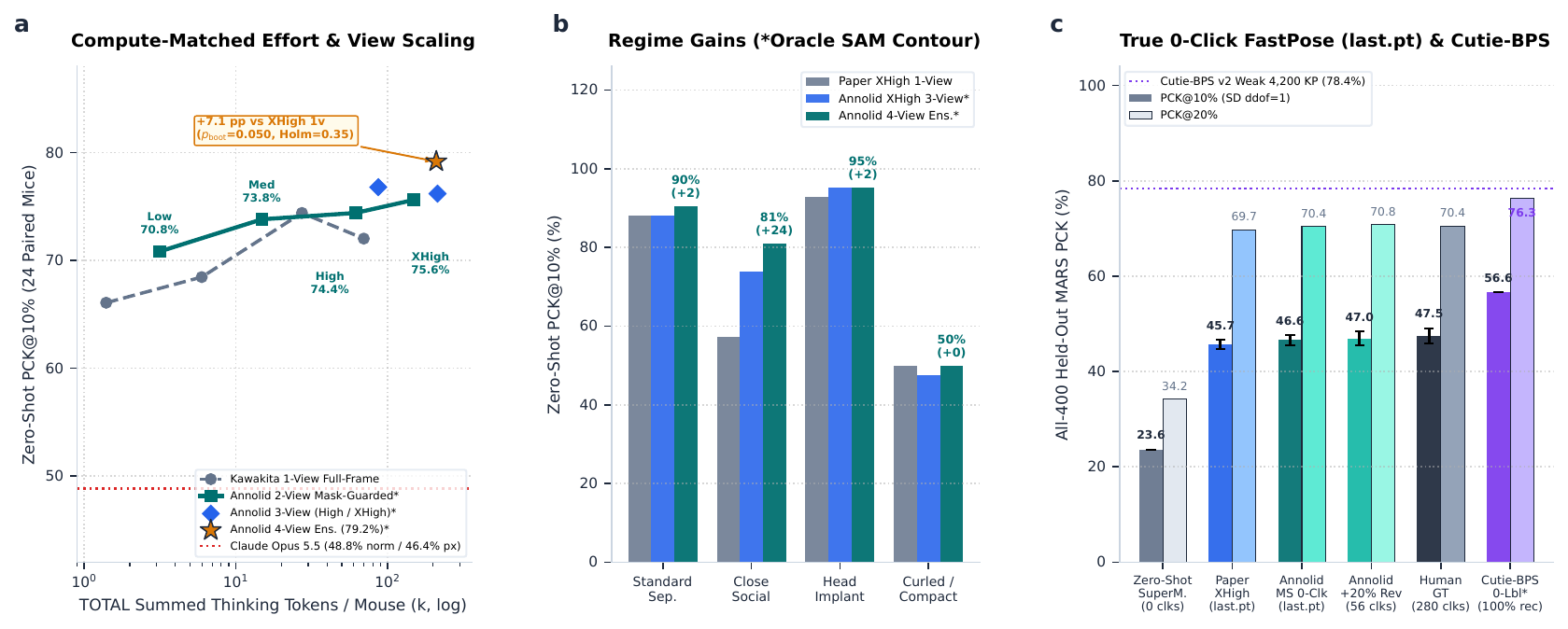}
  \caption{\textbf{When Pose Is Needed (Caltech MARS): Compute-Matched Effort Scaling, Regime Gains, and Zero-Click (\code{last.pt}) Downstream FastPose.} \textbf{(a)} Zero-shot PCK@10\% ($24$ paired mice / $168$ kps) plotted against total summed thinking tokens per mouse (log scale) across consistent view-count curves plus native-pixel versus $0$--$1000$ \code{Claude Opus 5.5}. \textbf{(b)} Stratified regime breakdown (*using oracle SAM~2.1~\cite{ravi2025sam2} target contours). \textbf{(c)} Downstream $3$-seed \code{FastPose-SuperMouse} across all $400$ held-out MARS mice ($2{,}800$ kps) using zero-validation-leakage \code{last.pt} checkpoints (SD \code{ddof=1}) alongside $100\%$-recall oracle-mask \code{Cutie-BodyPartSeg v2}.}
  \label{fig:mars_pose}
\end{figure}

\subsection{Compute-Matched Zero-Shot Scaling and Cross-Family Audit}
On $24$ stratified paired MARS mice ($12$ frames, $168$ keypoints), Table~\ref{tab:mars_zs} and Figure~\ref{fig:mars_pose}a--b reproduce Kawakita~\cite{kawakita2026keypoint} across four \code{gemini-4-neon} effort tiers plus \code{claude-opus-5-5-high}, reporting exact call counts, total summed thinking tokens, and reference USD per mouse. Annolid's mask-guarded multi-view fusion raises PCK@10\% at \code{low} ($66.1 \to 70.8\%$), \code{medium} ($68.5 \to 73.8\%$, lowest mean error $17.13\,\text{px}$), and \code{xhigh} ($72.0 \to 75.6\%$/$76.2\%$), while \code{high\_2v} matches \code{high\_full} overall at $74.4\%$ (lifting \code{close\_social} from $66.7\%$ to $78.6\%$) and \code{high\_3v} advances to $76.8\%$, peaking at $79.2\%$ PCK@10\% ($81.0\%$ \code{close\_social}) in the $4$-view \code{XHigh+High} ensemble. Because the $+7.14\,\text{pp}$ paired delta versus \code{xhigh\_full} ($p_{\text{boot}}=0.050$, $p_{\text{Holm}}=0.349$, sign-flip $p=0.156$; $+3.11\,\text{pp}$, $p_{\text{boot}}=0.084$ excluding the single outlier \code{MARS\_top\_08295\_black}) is underpowered on $12$ frames, we emphasize practical effect size and independent $40$-mouse mask-free downstream transfer. Re-querying \code{Claude Opus 5.5} in native pixel coordinates yielded $46.4\%$ PCK@10\% / $70.2\%$ PCK@20\% (versus $48.8\%$ / $71.4\%$ in $0$--$1000$), confirming that the $\sim 25\,\text{pp}$ gap is not a coordinate-normalization artifact.

\begin{table}[t]
  \centering
  \caption{\textbf{Experiment 3A (Caltech MARS Zero-Shot, $24$ Paired Mice / $168$ Keypoints):} Verified metrics from \code{mars\_remediated\_audit.json} reporting total summed compute per mouse across all views with explicit paired entries for every merged row. Asterisks (*) denote GT-seeded SAM~2.1~\cite{ravi2025sam2} oracle target contours.}
  \label{tab:mars_zs}
  \scriptsize
  \renewcommand{\arraystretch}{1.10}
  \setlength{\tabcolsep}{2.6pt}
  \resizebox{\textwidth}{!}{%
  \begin{tabular}{@{}l l r r r r r r r r r@{}}
    \toprule
    Condition / Method & Model(s) & Calls & \textbf{PCK@10 (95\% CI)} & PCK@20 & Med px & Mean px & Close Soc. & Tot Think & Wall s & Ref USD \\
    \midrule
    Claude Opus 5.5 ($0$--$1000$ / px)* & \code{opus-5-5-high} & $1$ & $48.8\% / 46.4\%$ & $71.4 / 70.2\%$ & $17.27 / 20.74$ & $34.32 / 35.31$ & $52.4 / 61.9\%$ & $0$ & $17.6 / 19.8$ & $\$0.60 / \$0.61$ \\
    Kawakita Full-Frame (1-View) & \code{neon-low / med} & $1$ & $66.1\% / 68.5\%$ & $84.5 / 84.5\%$ & $10.95 / 10.77$ & $18.29 / 18.24$ & $64.3 / 64.3\%$ & $1.4\text{k} / 6.0\text{k}$ & $20.7 / 54.8$ & $\$0.06 / \$0.10$ \\
    Annolid Multi-Scale (2-View)* & \code{neon-low / med} & $2$ & $70.8\% / 73.8\%$ & $85.1 / 85.7\%$ & $10.55 / 10.60$ & $17.74 / \best{17.13}$ & $64.3 / 73.8\%$ & $3.2\text{k} / 14.9\text{k}$ & $43.8 / 128.2$ & $\$0.11 / \$0.21$ \\
    Kawakita Full-Frame (1-View) & \code{neon-high} & $1$ & $74.4\%$ $[57.7, 88.7]$ & $\best{86.9\%}$ & $10.99$ & $18.65$ & $66.7\%$ & $27{,}320$ & $208.7$ & $\$0.30$ \\
    Annolid Mask-Guarded 2- / 3-View* & \code{neon-high} & $2 / 3$ & $74.4\% / 76.8\%$ & $81.6 / 86.3\%$ & $10.43 / 9.65$ & $21.99 / 17.32$ & $78.6 / 78.6\%$ & $61.6\text{k} / 87.1\text{k}$ & $473 / 692$ & $\$0.67 / \$0.95$ \\
    Kawakita Full-Frame (1-View) & \code{neon-xhigh} & $1$ & $72.0\%$ $[56.6, 85.1]$ & $82.1\%$ & $11.72$ & $26.06$ & $57.1\%$ & $69{,}806$ & $521.1$ & $\$0.73$ \\
    Annolid Mask-Guarded 2- / 3-View* & \code{neon-xhigh} & $2 / 3$ & $75.6\% / 76.2\%$ & $85.1 / \best{86.9\%}$ & $\best{9.54} / 9.78$ & $17.89 / 17.60$ & $73.8 / 73.8\%$ & $148\text{k} / 214\text{k}$ & $1104 / 1587$ & $\$1.55 / \$2.23$ \\
    \rowcolor{arxivbg}
    \textbf{Annolid XHigh+High 4-View*} & \code{xhigh+high} & $4$ & $\best{79.2\%}$ $[67.9, 89.3]^\dagger$ & $85.7\%$ & $9.58$ & $17.57$ & $\best{81.0\%}$ & $209{,}857$ & $1{,}577.2$ & $\$2.21$ \\
    \bottomrule
  \end{tabular}%
  }
  \\[3pt]
  {\scriptsize $^\dagger$Vs.\ \code{xhigh\_full}: $+7.14\,\text{pp}$ ($p_{\text{boot}}=0.050$, $p_{\text{Holm}}=0.349$, sign-flip $p=0.156$; excl.\ \code{08295\_black}: $+3.11\,\text{pp}$, $p_{\text{boot}}=0.084$); vs.\ \code{high\_full}: $+4.76\,\text{pp}$ ($p_{\text{boot}}=0.291$).}
\end{table}

\subsection{Zero-Click Downstream \texorpdfstring{\code{FastPose}}{FastPose} (\texorpdfstring{\code{last.pt}}{last.pt}) and \texorpdfstring{\code{Cutie-BPS v2}}{Cutie-BPS v2}}
On $N=20$ independent, $100\%$ mask-free MARS training frames ($40$ mice / $280$ keypoints outside a $\pm 15$-frame guard band), Annolid's coarse-to-fine self-crop improved training-label accuracy from $88.2\%$ to $91.1\%$ PCK@10\% ($7.39\,\text{px}$, $-24.3\%$ error), reaching $94.3\%$ after reviewing the $20\%$ ($56/280$) highest-uncertainty keypoints. Evaluating deterministic $45$-epoch zero-validation-leakage \code{last.pt} checkpoints (Annolid \code{FastPose} module~\cite{yang2024annolid}) across all $400$ held-out mice ($2{,}800$ keypoints; Table~\ref{tab:downstream}, Figure~\ref{fig:mars_pose}c) confirms that $0$-click \code{Annolid MS} outperforms Kawakita \code{XHigh} across $3/3$ seeds ($46.6\pm 1.1\%$ versus $45.7\pm 1.0\%$) and recovers $98.1\%$ of Human-GT PCK@10\% and $99.9\%$ of Human-GT PCK@20\% ($70.4\%$ versus $70.4\%$), while $56$ reviewed clicks ($20\%$) reach $70.8\%$ PCK@20\% ($+0.3\,\text{pp}$ above $280$-click Human GT). Conditioned on \code{FastPose}'s $94.2\%$ detected instances, $0$-click \code{Annolid MS} attains $49.5\%$ PCK@10\% / $74.7\%$ PCK@20\%, narrowing the gap to Annolid's $581\,\text{KB}$ chirality-free \code{Cutie-BodyPartSeg v2} module~\cite{yang2024annolid} ($76.3\%$ PCK@20\% $0$-label synthetic / $78.4\%$ weak-$4{,}200$ MARS KPs, evaluated on $100\%$-recall oracle SAM masks) to $1.6\,\text{pp}$ while illustrating why Q3 mask conditioning excels under severe occlusion.

\begin{table}[t]
  \centering
  \caption{\textbf{Experiment 3B (All $400$ Held-Out MARS Mice / $2{,}800$ KPs):} Zero-val-leakage $3$-seed \code{FastPose-SuperMouse} (\code{last.pt}, SD \code{ddof=1}) vs.\ oracle-mask \code{Cutie-BodyPartSeg v2} (both in Annolid~\cite{yang2024annolid}).}
  \label{tab:downstream}
  \footnotesize
  \renewcommand{\arraystretch}{1.10}
  \setlength{\tabcolsep}{6.0pt}
  \begin{tabular}{@{}l r r r r r@{}}
    \toprule
    Model (Eval: All $400$ Mice) & Clicks & Rec & PCK@10 ($\pm$SD) & PCK@20 & Med px \\
    \midrule
    Zero-Shot \code{SuperMouse} & $0$ & $59.2\%$ & $23.6\%$ & $34.2\%$ & $27.11$ \\
    Kawakita \code{XHigh} $\to$ FP (\code{last.pt}) & $0$ & $94.4\%$ & $45.7\pm 1.0\%$ & $69.7\%$ & $18.77$ \\
    \rowcolor{arxivbg}
    Annolid MS $\to$ FP (\code{last.pt})$^\dagger$ & $\best{0}$ & $94.2\%$ & $46.6\pm 1.1\%$ & $70.4\%$ & $18.40$ \\
    \rowcolor{arxivbg}
    Annolid MS+20\% Rev (\code{last.pt}) & $56$ & $94.4\%$ & $47.0\pm 1.4\%$ & $\best{70.8\%}$ & $18.29$ \\
    Human GT Oracle $\to$ FP (\code{last.pt}) & $280$ & $95.0\%$ & $47.5\pm 1.6\%$ & $70.4\%$ & $18.21$ \\
    \midrule
    \code{Cutie-BPS v2} (0-Lbl Synth., $1\times$)* & $0$ & $100\%$ & $\best{56.6\%}$ & $76.3\%$ & $\best{14.24}$ \\
    \code{Cutie-BPS v2} (Weak $4{,}200$ KP, D4)* & $4{,}200$ & $100\%$ & $56.4\%$ & $\best{78.4\%}$ & $14.55$ \\
    \bottomrule
  \end{tabular}
  \\[3pt]
  {\scriptsize $^\dagger$Conditional on $94.2\%$ detected instances: $49.5\%$ PCK@10 / $74.7\%$ PCK@20. *Evaluated on oracle SAM~2.1 masks.}
\end{table}

\section{Mondrian Conformal Calibration, Cohort Economics, and Five Negative Results}
\label{sec:conformal}

\begin{figure}[t]
  \centering
  \includegraphics[width=\textwidth]{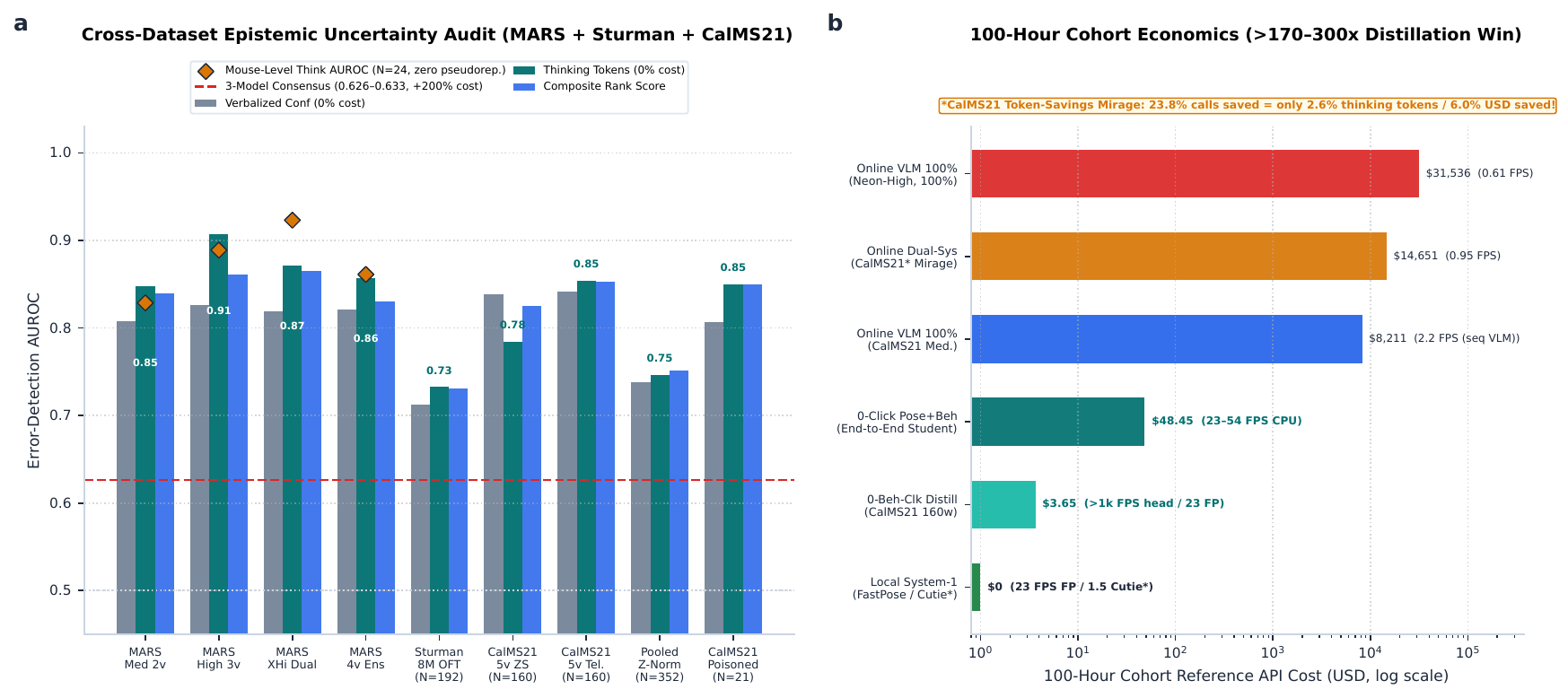}
  \caption{\textbf{De-Confounded Cross-Dataset Epistemic Uncertainty Audit and $100$-Hour Cohort Economics.} \textbf{(a)} Error-detection AUROC across MARS ($24$ mice, including non-pseudoreplicated mouse-level diamonds), Sturman $8$-Mouse OFT ($N=192$), CalMS21 $5$-Video Official GT ($N=160$, zero-shot and telemetry), within-assay z-scored pooled ($N=352$: $0.746$ \code{thinking\_tokens}, removing $+6.3\,\text{pp}$ cross-assay confounding), and CalMS21 dropout poisoning ($0.850$). \textbf{(b)} $100$-hour cohort reference API cost (log USD) with component-separated CPU throughput: $0$-behavior-click distillation ($\$3.65$), full end-to-end $0$-click pose+behavior distillation ($\$48.45$), and online VLM routing ($\$8.2\text{k}$--$\$31.5\text{k}$ agent-CLI; $\$3.5\text{k}$--$\$8.6\text{k}$ stateless API), highlighting the CalMS21 token-savings mirage.}
  \label{fig:think_neg}
\end{figure}

\begin{figure}[t]
  \centering
  \includegraphics[width=\textwidth]{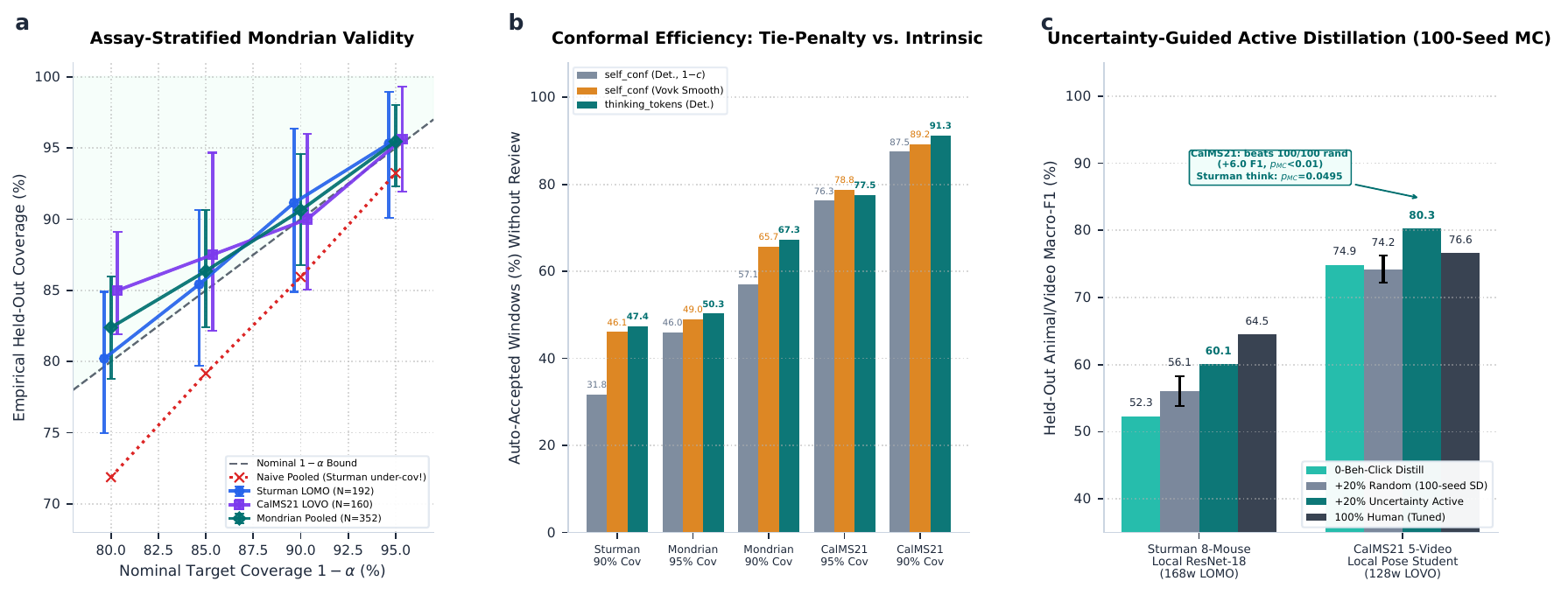}
  \caption{\textbf{Assay-Stratified Mondrian Conformal Calibration, Smooth Tie-Breaking Decomposition, and $100$-Seed Active Distillation.} \textbf{(a)} Strict Leave-One-Animal/Video-Out empirical coverage versus nominal $1-\alpha \in \{80\%, 85\%, 90\%, 95\%\}$ (error bars: $95\%$ cluster CIs) with zero softmax logits: Mondrian calibration satisfies every target across Sturman ($N=192$), CalMS21 Telemetry ($N=160$), and Pooled ($N=352$: $95.5\%$ at $95\%$, $90.6\%$ at $90\%$, zero under-coverage in either assay), whereas naive unstratified cross-assay pooling (red dotted) silently under-covers Sturman by $-1.8$ to $-8.1\,\text{pp}$. \textbf{(b)} Conformal efficiency decomposing discrete tie penalties on \code{self\_conf} (gray) versus Vovk-smoothed \code{self\_conf} (amber) versus deterministic \code{thinking\_tokens} (teal): \code{thinking\_tokens} recovers $+8.6$--$14.4\,\text{pp}$ tie penalty deterministically plus $+1.3$--$2.1\,\text{pp}$ intrinsic ranking gain. \textbf{(c)} $100$-seed Monte Carlo active distillation ($\pm 1$ SD error bars): uncertainty-guided $+20\%$ review beats $100/100$ random draws on CalMS21 ($80.3\%$ vs.\ $74.2\pm 2.0\%$, $p_{\text{MC}}<0.01$) and $95/100$ on Sturman (\code{thinking\_tokens}-only $60.1\%$ vs.\ $56.1\pm 2.2\%$, $p_{\text{MC}}=0.0495$).}
  \label{fig:conformal}
\end{figure}

\subsection{De-Confounded Uncertainty Audit, Mondrian Validity, and Smooth Tie Decomposition}
Pooling raw \code{thinking\_tokens} across heterogeneous assays introduces Simpson-like domain confounding: Sturman zero-shot has higher mean reasoning tokens ($1{,}519$) and lower accuracy ($60.9\%$) than CalMS21 telemetry ($919$ tokens, $85.0\%$ accuracy), inflating raw pooled AUROC by $+6.3\,\text{pp}$ ($0.809$ raw versus $0.746$ within-assay z-scored; matched zero-shot pairing: $0.761$ raw versus $0.742$ z-scored) and causing naive unstratified conformal pooling to under-cover Sturman by $-4.1\,\text{pp}$ at $90\%$ ($85.9\%$) and $-8.1\,\text{pp}$ at $80\%$ ($71.9\%$; Figure~\ref{fig:conformal}a, red dotted curve).

Assay-stratified Mondrian conformal calibration (Proposition~\ref{prop:conformal}, with strictly inductive calibration-only composite ranks; Table~\ref{tab:conformal}, Figures~\ref{fig:think_neg}a and~\ref{fig:conformal}a--b) resolves this defect cleanly:
\begin{itemize}
  \item \textbf{Zero Under-Coverage Across Assays and Targets.} Using \code{thinking\_tokens}, Mondrian calibration achieves $95.45\%$ at $95\%$ ($\min$-assay $95.31\%$), $90.62\%$ at $90\%$ ($\min$-assay $90.00\%$), $86.36\%$ at $85\%$ ($\min$ $85.42\%$), and $82.39\%$ at $80\%$ ($\min$ $80.21\%$) across all $352$ windows ($13$ unseen subjects). We also disclose standalone zero-shot CalMS21, where $G=5$ attack-versus-mount video heterogeneity yields $91.88\%$ at $95\%$ and $88.75\%$ at $90\%$, motivating online adaptive conformal updates~\cite{gibbs2021aci} when cohorts mix disjoint phenotypes.
  \item \textbf{Tie-Penalty vs.\ Intrinsic Ranking Decomposition (Vovk Smooth Conformal).} Comparing deterministic \code{self\_conf}, Vovk-smoothed \code{self\_conf}, and deterministic \code{thinking\_tokens} at $90\%$ target coverage (Table~\ref{tab:conformal}, Figure~\ref{fig:conformal}b) explains why continuous reasoning counts outperform verbalized confidence operationally: on Sturman OFT, discrete ties penalize deterministic \code{self\_conf} by $-14.4\,\text{pp}$ ($31.8\%$ deterministic versus $46.1\%$ Vovk-smoothed), whereas deterministic \code{thinking\_tokens} reaches $47.4\%$ ($+15.6\,\text{pp}$ deterministic, $+1.3\,\text{pp}$ above smoothed \code{self\_conf}) without randomized tie-breaking. On CalMS21 telemetry ($91.3\%$ versus $89.2\%$ smoothed / $87.5\%$ deterministic) and Mondrian-352 ($67.3\%$ versus $65.7\%$ smoothed / $57.1\%$ deterministic), \code{thinking\_tokens} eliminates $+8.6\,\text{pp}$ of tie loss deterministically while adding $+1.6$--$2.1\,\text{pp}$ in intrinsic ranking efficiency.
  \item \textbf{Spatial Keypoints (MARS, $24$ Mice).} For keypoint localization, \code{thinking\_tokens} attains $0.79$--$0.91$ keypoint AUROC, $0.83$--$0.93$ non-pseudoreplicated mouse-level AUROC ($\rho=0.71$--$0.84$), and $0.67$--$0.79$ within-regime AUROC, substantially exceeding $3$-model consensus ($0.626$--$0.633$) at zero extra inference cost.
\end{itemize}

\begin{table}[t]
  \centering
  \caption{\textbf{Assay-Stratified Mondrian Logit-Free Split Conformal Verification (LOGO CV, Zero Softmax Logits):} Deterministic empirical coverage (Emp.), minimum-stratum coverage (MinS), deterministic / Vovk-smoothed auto-accept rates (Auto-Acc), accepted accuracy (On-Acc), and mean set size $|C(X)| \in [1,4]$.}
  \label{tab:conformal}
  \footnotesize
  \renewcommand{\arraystretch}{1.10}
  \setlength{\tabcolsep}{4.8pt}
  \begin{tabular}{@{}l l r r r r r@{}}
    \toprule
    Benchmark ($N, G$) & Signal (AUROC) & $1{-}\alpha$ & Emp.\ (MinS) & Auto-Acc (Det/Smo) & On-Acc & $|C|$ \\
    \midrule
    Sturman OFT & \code{self\_conf} ($0.712$) & $90\%$ & $93.2\%$ & $31.8 / 46.1\%$ & $78.7\%$ & $3.05$ \\
    ($192, 8$ mice) & \textbf{\code{think\_tok} ($0.733$)} & $90\%$ & $\best{91.2\%}$ & $\best{47.4} / 48.3\%$ & $\best{81.3\%}$ & $\best{2.58}$ \\
    & \textbf{\code{think\_tok} ($0.733$)} & $95\%$ & $\best{95.3\%}$ & $27.6 / 29.7\%$ & $83.0\%$ & $3.17$ \\
    \midrule
    CalMS21 Tel. & \code{self\_conf} ($0.841$) & $95\%$ & $94.4\%$ & $76.3 / 78.8\%$ & $92.6\%$ & $1.71$ \\
    ($160, 5$ vids) & \textbf{\code{think\_tok} ($0.854$)} & $95\%$ & $\best{95.6\%}$ & $\best{77.5} / 79.3\%$ & $\best{94.4\%}$ & $\best{1.68}$ \\
    & \code{self\_conf} ($0.841$) & $90\%$ & $91.3\%$ & $87.5 / 89.2\%$ & $90.0\%$ & $1.38$ \\
    & \textbf{\code{think\_tok} ($0.854$)} & $90\%$ & $\best{90.0\%}$ & $\best{91.3} / 91.4\%$ & $89.0\%$ & $\best{1.26}$ \\
    \midrule
    Mondrian 352 & \code{self\_conf} ($0.739$z) & $95\%$ & $95.2\,(94.4)\%$ & $46.0 / 49.0\%$ & $89.5\%$ & $2.62$ \\
    ($352, 13$ grp) & \textbf{\code{think\_tok} ($0.746$z)} & $95\%$ & $\best{95.5\,(95.3)\%}$ & $\best{50.3} / 52.2\%$ & $\best{91.0\%}$ & $\best{2.49}$ \\
    & \code{self\_conf} ($0.739$z) & $90\%$ & $92.3\,(91.3)\%$ & $57.1 / 65.7\%$ & $86.6\%$ & $2.29$ \\
    \rowcolor{arxivbg}
    & \textbf{\code{think\_tok} ($0.746$z)} & $90\%$ & $\best{90.6\,(90.0)\%}$ & $\best{67.3} / 67.9\%$ & $86.1\%$ & $\best{1.98}$ \\
    \rowcolor{arxivwarnbg}
    Naive Pooled* & \code{think\_tok} (conf.) & $90\%$ & $90.1\,(\mathbf{85.9})\%$ & $67.9\%$ (Stur.\ $-4.1\text{pp}$) & $85.4\%$ & $1.96$ \\
    \bottomrule
  \end{tabular}
  \\[3pt]
  {\scriptsize z = within-assay z-scored AUROC. *Naive unstratified pooling under-covers Sturman ($85.9\%$ at $90\%$, $71.9\%$ at $80\%$), cured completely by Mondrian stratification.}
\end{table}

\subsection{Cohort Economics, Stateless vs.\ Agent-CLI Costs, and the Call-vs.-Token Mirage}
On CalMS21, skipping clean separated windows eliminates $23.8\%$ of VLM API calls yet saves only $2.6\%$ of thinking tokens ($6.0\%$ USD, $7.9\%$ wall-clock time), because ambiguous contact windows consume $5\text{k}$--$32\text{k}$ reasoning tokens whereas routine windows consume $\sim 600$--$1{,}200$. Scaling measured per-window token counts to $100$-hour ($360{,}000$-window) cohorts (Table~\ref{tab:economics}, Figure~\ref{fig:think_neg}b) separates component throughput and contrasts our measured multi-turn agent-CLI harness ($5\text{k}$--$22\text{k}$ system/tool input tokens) with direct stateless multimodal API calls ($\sim 1{,}900$ input tokens plus measured output/thinking tokens):
\begin{itemize}
  \item \textbf{One-Time Distillation Costs.} Zero-behavior-click distillation costs $\$3.65$ on CalMS21 ($160\text{w}$; $\$2.64$ stateless API) and $\$7.69$ on Sturman ($192\text{w}$; $\$4.56$ stateless API). Adding one-time MARS $20$-frame pose bootstrapping ($\$44.80$) brings complete end-to-end $0$-click pose-plus-behavior distillation to $\$48.45$---more than $170$--$300\times$ cheaper than online \code{neon-medium} ($\$8.2\text{k}$--$\$14.4\text{k}$ agent-CLI; $\$5.9\text{k}$--$\$8.6\text{k}$ stateless API) and $70$--$90\times$ cheaper than fast-tier \code{neon-low} stateless API ($\$3.5\text{k}$--$\$4.2\text{k}$).
  \item \textbf{Component-Separated Local Throughput.} On CPU, \code{FastPose} ONNX FP32 runs at $23.0\,\text{FPS}$ ($2$-mouse) and $54.5\,\text{FPS}$ ($1$-mouse), \code{ResNet-18} local visual encoding runs at $21.4$--$34.8\,\text{FPS}$, and distilled behavior heads exceed $1{,}000\,\text{FPS}$, whereas neural \code{Cutie} VOS runs at $1.47$--$1.74\,\text{FPS}$ on CPU alone (requiring Apple MPS or CUDA GPU acceleration for real-time multi-animal VOS).
\end{itemize}

\begin{table}[t]
  \centering
  \caption{\textbf{Cohort Economics ($1$-Hr vs.\ $100$-Hr $30\,\text{FPS}$ Cohorts) and Component-Separated Throughput:} Measured agent-CLI costs (plus stateless direct-API equivalents at $1.9\text{k}$ input tokens) under Gemini Pro-tier reference rates ($\$2/1\text{M}$ in, $\$12/1\text{M}$ out/thinking).}
  \label{tab:economics}
  \footnotesize
  \renewcommand{\arraystretch}{1.10}
  \setlength{\tabcolsep}{5.5pt}
  \begin{tabular}{@{}l r r r r@{}}
    \toprule
    Deployment Strategy & Batch / $1$-hr & $100$-hr CLI & $100$-hr Direct & Throughput \\
    \midrule
    Local System-1 (\code{FastPose} / \code{Cutie}*) & $\best{\$0.00}$ & $\best{\$0}$ & $\best{\$0}$ & $23$ FP / $1.5$ Cutie* \\
    \rowcolor{arxivbg}
    \textbf{0-Beh-Clk Distill (CalMS21 $160\text{w}$)} & $\best{\$3.65}$ & $\best{\$4}$ & $\best{\$3}$ & $>1\text{k}$ head / $23$ FP \\
    \rowcolor{arxivbg}
    \textbf{0-Clk Pose-Free Distill (Sturman $192\text{w}$)} & $\$7.69$ & $\best{\$8}$ & $\best{\$5}$ & $21.4\,\text{FPS}$ ResNet18 \\
    \rowcolor{arxivbg}
    \textbf{End-to-End 0-Clk Pose+Beh Student} & $\$48.45$ & $\best{\$48}$ & $\best{\$47}$ & $23$--$54\,\text{FPS}$ CPU \\
    Online Fast-Tier (\code{neon-low}, C21/ST) & $\$110 / \$188$ & $\$11.0\text{k} / \$18.8\text{k}$ & $\$3.5\text{k} / \$4.2\text{k}$ & $2.1$--$2.3\,\text{FPS}$ seq. \\
    Online Med.\ 100\% (C21 / ST) & $\$82 / \$144$ & $\$8.2\text{k} / \$14.4\text{k}$ & $\$5.9\text{k} / \$8.6\text{k}$ & $1.3$--$2.2\,\text{FPS}$ seq. \\
    Online Dual-Sys (\code{CalMS21} Mirage) & $\$146.51$ & $\$14{,}651$ & --- & $0.95\,\text{FPS}$ seq. \\
    Online High 100\% (\code{neon-high}) & $\$315.36$ & $\$31{,}536$ & --- & $0.61\,\text{FPS}$ seq. \\
    \bottomrule
  \end{tabular}
  \\[3pt]
  {\scriptsize *Pure CPU \code{Cutie} VOS runs at $1.47$--$1.74\,\text{FPS}$; use MPS/CUDA GPU for real-time coat-identical VOS.}
\end{table}

\subsection{Five Documented Negative Results and the Telemetry Grounding Criterion}
Table~\ref{tab:negatives} records five intuitively appealing designs that degraded performance under controlled diagnostics, paired with their verified remedies in Annolid. Contrasting CalMS21 ($+8.1\,\text{pp}$, window-level McNemar $p=0.019$, where dyadic distance and velocity are physically separable) with our three-way Sturman OFT ablation ($-3.6\,\text{pp}$ under neutral raw scalars; $-5.2\,\text{pp}$ under a heuristic $<0.82\times$ rule) yields our \textbf{Telemetry Grounding Criterion}: \emph{quantitative kinematics should enter VLM prompts only when both recall-gated ($\ge 95\%$) and empirically class-separable; overlapping 2D scalar projections systematically bias multimodal reasoning toward the majority background class even under strictly neutral wording.}

\begin{table}[t]
  \centering
  \caption{\textbf{Five Documented Negative Results and Verified Engineering Cures in Annolid.} Scope explicitly distinguishes single-instance diagnostics ($N=1$) from controlled multi-animal ablations ($N=8, 21, 192$).}
  \label{tab:negatives}
  \footnotesize
  \renewcommand{\arraystretch}{1.12}
  \setlength{\tabcolsep}{4.0pt}
  \begin{tabularx}{\textwidth}{>{\bfseries\raggedright\arraybackslash}p{1.38in} >{\raggedright\arraybackslash}p{0.62in} >{\raggedright\arraybackslash}X >{\raggedright\arraybackslash}X}
    \toprule
    Negative Result & Scope & Observed Failure Mode & Verified Cure in Annolid \\
    \midrule
    1.\ Exterior $0$--$1000$ Ruler Borders & $N=1$ diagnostic & Adding an exterior white coordinate frame on \code{MARS\_top\_00035\_black} degraded median error $+87\%$ ($4.7 \to 8.8\,\text{px}$) and inflated thinking tokens $+71\%$ by misaligning full-bleed grounding. & Strictly full-bleed crops ($0\,\text{px}$ margin) + $2\times$ cubic upscale \& LAB CLAHE (\code{prepare\_fullbleed\_crop}). \\
    2.\ Visual Overlay Self-Refinement & $N=8/24$ mice & Redrawing draft dots onto the $2\times$ crop dropped PCK@10\% ($76.2\% \to 75.0\%$) and crashed confidence AUROC ($0.781 \to 0.671$) via visual confirmation bias. & Fuse independent multi-scale views via mask-guarded consensus instead of overlaying noisy drafts. \\
    3.\ Uncropped \code{xhigh} Over-Thinking Flip & $N=1$ diagnostic & On huddled \code{MARS\_top\_08295\_black}, uncropped \code{xhigh} burned $145{,}368$ thinking tokens and reasoned itself into a $143.4\,\text{px}$ polarity flip ($0\%$ PCK). & $1\,\text{px}$ target contour + full-bleed crop solved the exact same mouse at $85.7\%$ PCK@10\% ($7.4\,\text{px}$). \\
    4.\ Sentinel Dropout Telemetry Poisoning & $N=21$ windows & Injecting default $300\,\text{px}$ sentinel distances during CalMS21 huddle dropouts dropped VLM accuracy $90.5\% \to 76.2\%$ (Huddle F1 $92.3\% \to 66.7\%$), spiking thinking tokens ($\text{AUROC}=0.850$). & \textbf{Recall-Gated Telemetry} (suppress distances when $\text{recall}_w < 0.95$) restored $90.5\%$ accuracy ($92.3\%$ Huddle F1) in closed-loop test. \\
    5.\ Non-Separable Overhead Scalar Telemetry & $N=192$ ($8$ mice, $3$-way) & Because overhead rearing has median $L_w/L_{\text{med}}=0.992\times$ ($91.7\% \ge 0.82\times$), even \textbf{neutral raw scalars} dropped accuracy $60.9\% \to 57.3\%$ ($20/20$ broken windows shifted to \code{Other}); adding a $<0.82\times$ rule dropped it further to $55.7\%$ ($24/26$ to \code{Other}, ECE $0.355$). & Enforce the \textbf{Telemetry Grounding Criterion}: inject only recall-gated, empirically separable kinematics (as on CalMS21) and never hardcode uncalibrated cross-camera ratios. \\
    \bottomrule
  \end{tabularx}
\end{table}

\section{Open Frontiers, Limitations, and Practical Guide}

\paragraph{Four Enduring Research Frontiers.}
Looking beyond today's specific models, four structural problems will shape the next decade of computational ethology:
(1) \emph{Minimal scene-affordance graphs:} coupling chirality-free body-part regions with low-dimensional affordance channels (wall boundaries, tether flags, contact topology) under predictive $\mathcal{V}$-information bottlenecks~\cite{xu2020vinfo} to eliminate both $\Delta_{\text{arena}}$ and $\Delta_{\text{morph}}$ without per-camera clicking;
(2) \emph{Online adaptive conformal ethograms:} extending our Mondrian split-conformal \code{thinking\_tokens} framework via Adaptive Conformal Inference~\cite{gibbs2021aci} to preserve validity across drifting longitudinal cohorts and propagate finite-sample error bounds directly onto bout durations and treatment-group $p$-values;
(3) \emph{Effect-size-first multi-animal benchmarks:} pairing keypoint PCK with downstream biological distortion ($|\hat{\mathcal{A}}-\mathcal{A}^{\star}|$) and $\varepsilon_{\text{contact}}$ bounds (Proposition~\ref{prop:bsc}) on coat-identical social assays; and
(4) \emph{Continuous closed-loop active distillation:} triggering System-2 VLM auditing and refreshing local \code{FastPose}/\code{Cutie}/\code{TCN} students automatically whenever Mondrian abstention rises on new apparatus, strains, or illumination.

\paragraph{Limitations.}
Five methodological boundaries warrant explicit disclosure: (1) under severe inter-phenotype distribution shift (standalone zero-shot CalMS21 LOVO across $2$ attack-only versus $3$ mount-only videos), finite-group exchangeability is perturbed ($91.88\%$ coverage at $95\%$), motivating adaptive conformal updates~\cite{gibbs2021aci}; (2) single-view overhead monocular cameras fundamentally obscure vertical 3D elevation during free-standing \code{Unsupported} rearing ($0.405$ VLM F1) and depress rare-class precision under natural prevalence ($2.5\%$ Grooming yields $0.188$ raw precision), requiring conformal abstention, bout-level post-processing, or multi-view/arena-calibrated distillation; (3) MARS Experiment~3A (\code{SAM-Contour}) and \code{Cutie-BPS v2} use GT-seeded SAM~2.1 oracle instance masks, whereas MARS Experiment~3B ($N=20$ \code{FastPose}), Sturman $8$-Mouse OFT, CalMS21 $5$-Video distillation, and \code{maDLC Tri-Mouse} Frame-0 propagation are $100\%$ per-frame oracle-mask-free; (4) CalMS21 $5$-video video-clustered inference ($G=5$) carries wide intervals due to inter-video phenotype heterogeneity, so we report window-level McNemar alongside video-clustered CIs; and (5) \code{thinking\_tokens} exposure varies across model providers (e.g., $0$ on \code{claude-opus-5-5-high}), where Annolid falls back automatically to Vovk-smoothed verbalized \code{self\_conf} ($\text{AUROC}=0.853$).

\paragraph{Practical Decision Guide for Neuroscience Laboratories.}
Using Annolid's \code{PerceptionRouterTool}: (1) \emph{skip pose} for short apparatus or hardware audits ($\le 15\,\text{min}$, Q1), and apply pose-free background-subtracted dyad zooming whenever interacting animals occupy a small fraction of the frame ($+19.0\,\text{pp}$ zero-shot \code{attack} F1); for overhead anxiety ethograms or rare behaviors ($<5\%$ prevalence), pair VLM outputs with conformal abstention, bout smoothing, or local arena-pose distillation; (2) \emph{never publish unlinked multi-animal pose} for directional social biology---anchor tracks with neural \code{Cutie} VOS (rescuing $+35.1\,\text{pp}$ official human-GT F1 on \code{mouse083} and $100.0\%$ zero-reset identity on coat-identical Tri-Mouse; run on MPS/CUDA for real-time speed) and enable a $5\,\text{px}$ mask-touch fallback for tight huddles (Q3); (3) \emph{never hand-click $100\%$ of a new multi-hour cohort}---bootstrap $20$ pose frames for $0$-click \code{last.pt} \code{FastPose} (Q2), or distill recall-gated VLM drafts with $+20\%$ uncertainty-guided active review into local students (Q4, $\$3.65$--$\$48.45$ fixed API cost, $>170$--$300\times$ cheaper at $100\,\text{hr}$); and (4) \emph{always calibrate VLM abstention per assay via Mondrian split-conformal quantiles} on \code{thinking\_tokens} (or Vovk-smoothed \code{self\_conf} for non-reasoning APIs) while enforcing the Telemetry Grounding Criterion.

\paragraph{Conclusion.}
A measurement discipline matures when it stops treating its favorite representation as an axiom and begins asking what information that representation preserves, what it discards, and at what sample and computational cost. Asking \emph{``when should we estimate pose at all?''} does not discard markerless pose estimation; it places sparse keypoints, dense body-part masks, local visual classifiers, and multimodal reasoning models in their exact information-theoretic, statistical, and economic regimes. By unifying task-adaptive routing, zero-click and active teacher--student distillation, and assay-stratified Mondrian conformal error control inside Annolid, computational ethology can move beyond repetitive point-clicking toward rigorous, self-auditing behavioral science.

{\raggedright
\paragraph{Code \& Reproducibility.}
All production modules (\code{annolid/services/perception\_router.py}, \code{annolid/services/vlm\_benchmark\_kit.py}, \code{annolid/services/vlm\_keypoint\_draft*.py}, \code{annolid/core/agent/tools/perception\_router.py}), multi-dataset benchmark scripts (\code{scripts/benchmark\_sturman\_oft\_20mice\_pose.py}, \code{scripts/benchmark\_sturman\_oft\_multimouse\_visual\_and\_distill.py}, \code{scripts/benchmark\_calms21\_19videos\_bsc.py}, \code{scripts/benchmark\_calms21\_5videos\_visual\_and\_distill.py}, \code{scripts/benchmark\_madlc\_trimouse.py}, \code{scripts/benchmark\_cross\_model\_and\_zoom\_ablation.py}, \code{scripts/benchmark\_pooled\_conformal\_audit.py}, \code{scripts/benchmark\_pose\_vs\_parts\_vs\_agent.py}, \code{scripts/recompute\_mars\_remediation.py}), JSON-driven figure script (\code{scripts/plot\_beyond\_point\_clicking\_figures.py}), and agent skills (\code{.agents/skills/vlm-research-bench/SKILL.md}, \code{.agents/skills/research-paper-studio/SKILL.md}), together with companion repository notes for \code{FastPose} (\code{paper/annolid\_fastpose/}) and \code{Cutie-BodyPartSeg v2} (\code{paper/parts\_before\_points/}), are open-source in Annolid at \url{https://github.com/healthonrails/annolid}.\par}

\bibliographystyle{unsrtnat}
\bibliography{references}

\end{document}